\documentclass[10pt,twocolumn,letterpaper]{article}

\usepackage[T1]{fontenc}
\usepackage[pagenumbers]{cvpr}

\input{preamble}

\definecolor{cvprblue}{rgb}{0.21,0.49,0.74}
\usepackage[breaklinks,colorlinks,allcolors=cvprblue]{hyperref}

\makeatletter
\newcommand{\egohoirclassspacing}{%
  \setlength{\abovecaptionskip}{10pt}%
  \setlength{\textfloatsep}{20pt plus 2pt minus 4pt}%
  \setlength{\floatsep}{12pt plus 2pt minus 2pt}%
  \setlength{\dbltextfloatsep}{20pt plus 2pt minus 4pt}%
  \def\cvprsection{\@startsection{section}{1}{\z@}{-10pt plus -2pt minus -2pt}{7pt}{\large\bf}}%
  \def\cvprsubsection{\@startsection{subsection}{2}{\z@}{-8pt plus -2pt minus -2pt}{5pt}{\elvbf}}}
\newcommand{\egohoirtightspacing}{%
  \setlength{\abovecaptionskip}{5pt}%
  \setlength{\textfloatsep}{7pt plus 2pt minus 3pt}%
  \setlength{\floatsep}{6pt plus 2pt minus 2pt}%
  \setlength{\dbltextfloatsep}{7pt plus 2pt minus 3pt}%
  \def\cvprsection{\@startsection{section}{1}{\z@}{-8pt plus -2pt minus -2pt}{6pt}{\large\bf}}%
  \def\cvprsubsection{\@startsection{subsection}{2}{\z@}{-6pt plus -2pt minus -2pt}{4pt}{\elvbf}}}
\makeatother
\egohoirtightspacing

\def\confName{CVPR}
\def\confYear{2027}

\title{\bench: A Benchmark for Hand--Object Interaction\\ Recovery from Egocentric Video}

\author{Junzhe Wu$^{1,*}$\quad Mingrui Yu$^{2,*}$\quad Tiao Tan$^{1}$\quad Zheng Li$^{3}$\quad Jiaqi Sun$^{4}$\\
Bokui Chen$^{1,\dagger}$\quad Xingxing Zuo$^{5,\dagger}$\quad Hanqing Cui$^{4,\dagger}$\quad Yufei Jia$^{1,\dagger}$\\[3pt]
{\small $^{1}$Tsinghua University\qquad $^{2}$University of California, Berkeley\qquad $^{3}$The Hong Kong University of Science and Technology}\\[2pt]
{\small $^{4}$Motphys\qquad $^{5}$Mohamed bin Zayed University of Artificial Intelligence\qquad $^{*}$Equal contribution.\qquad $^{\dagger}$Corresponding authors.}}
\hypersetup{pdfauthor={Junzhe Wu, Mingrui Yu, Tiao Tan, Zheng Li, Jiaqi Sun, Bokui Chen, Xingxing Zuo, Hanqing Cui, Yufei Jia}}

\begin{document}
\makeatletter
\let\egohoir@originalmaketitle\@maketitle
\def\@maketitle{
   \egohoir@originalmaketitle
   \begin{center}
      \includegraphics[width=0.85\textwidth]{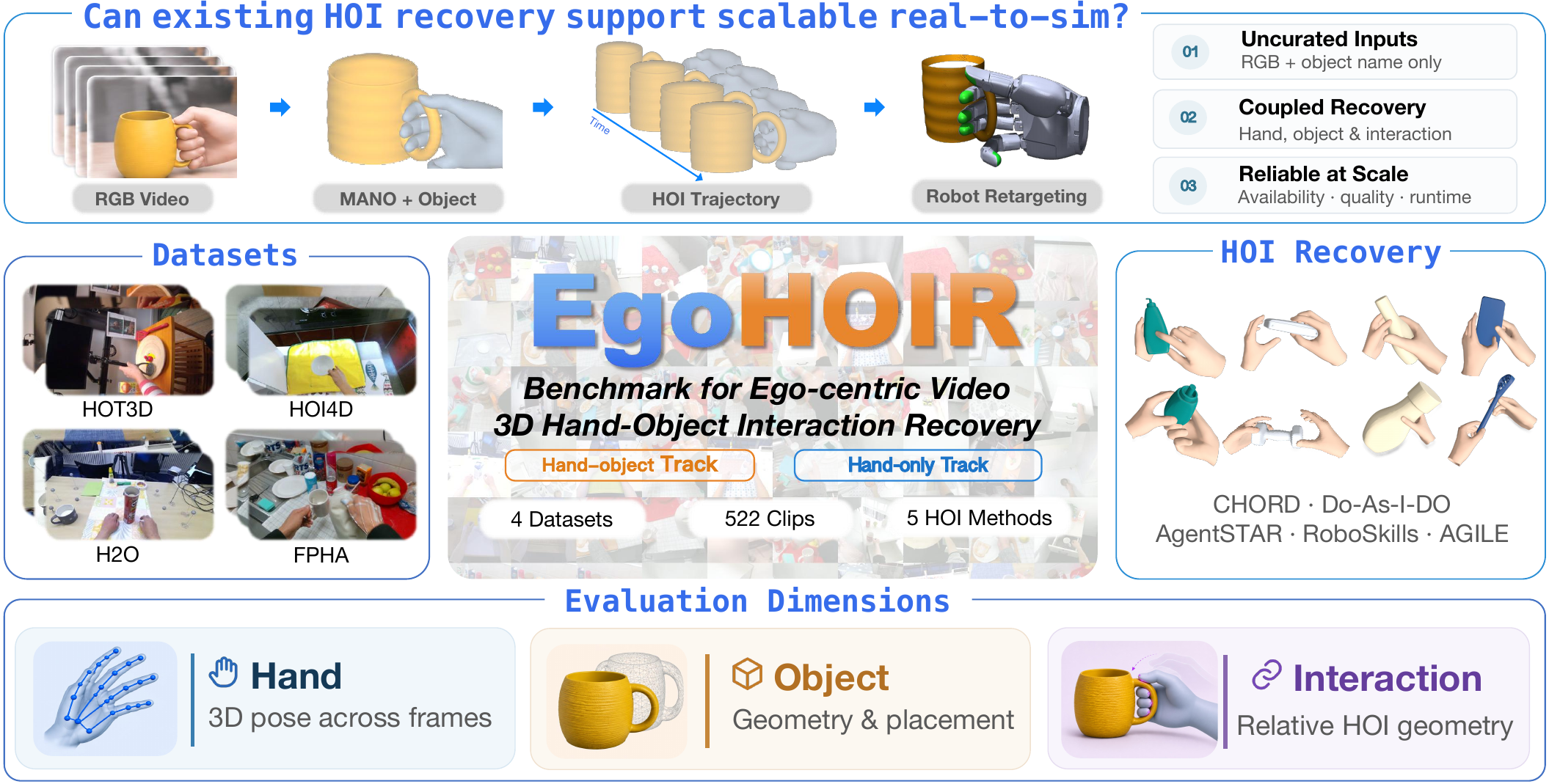}
   \end{center}
   \vspace{-1.4em}
   \refstepcounter{figure}\label{fig:teaser}
   \begin{center}
   \begin{minipage}{0.965\textwidth}
      {\small Figure~\thefigure.\ \ \textbf{Overview of \bench{}.} Turning egocentric human videos into scalable real-to-sim demonstrations for robot dexterous manipulation requires recovering 3D hands, objects, and their interactions. \bench{} benchmarks this recovery process on 522 clips from four datasets, evaluating hand pose, object geometry and pose, and relative hand--object geometry, alongside recovery availability and runtime. The results reveal substantial limitations of existing HOI recovery methods in recovery availability and interaction accuracy, highlighting the gap between current capabilities and the demands of scalable real-to-sim robot learning.\par}
   \end{minipage}
   \end{center}
   \vspace{-4pt}
}
\makeatother
\maketitle
\begin{abstract}
Egocentric human videos offer a scalable source of demonstrations for dexterous robot learning. Turning these videos into 3D interaction data, however, requires recovering hands, objects, and how they move relative to each other.
Although multi-stage recovery pipelines are increasingly used, existing benchmarks mainly test individual components or assume that object annotations are provided.
It remains unclear whether complete pipelines work reliably across diverse videos.
We introduce \textbf{\bench{}}, a system-level benchmark for complete hand--object interaction recovery from egocentric RGB video.
Given only video and an object name, EgoHOIR evaluates hand pose, object geometry and motion, their spatial relationships, and the availability of valid outputs across multiple datasets.
We evaluate five hand estimators, two complete pipelines, and exploratory agentic methods.
The results reveal substantial limitations: even the higher-coverage end-to-end pipeline passes geometric validity checks on only 53\% of clips, while large interaction errors in accepted reconstructions make it difficult to reliably recover fine-grained hand--object interactions and contact relationships.
Current recovery pipelines are also too slow to support large-scale video processing.
EgoHOIR establishes a unified foundation for evaluating and advancing complete HOI recovery.
Our findings further motivate more reliable and efficient recovery pipelines and HOI-specific foundation models that jointly capture hands, objects, and their interactions. Project page: \url{https://egohoir.github.io/}.
\end{abstract}

\section{Introduction}
\label{sec:intro}

Egocentric human videos offer a scalable source of demonstrations for learning dexterous robot manipulation~\cite{maniptrans,dexmachina,regrind,spider}. Reconstructing these demonstrations in simulation creates interactive environments where robots can explore actions and learn physics-aware policies through physical feedback, beyond reproducing observed motions. This requires recovering not only hand motion, but also the manipulated object's geometry and motion, together with the evolving hand–object spatial relationship. Such three-dimensional hand–object interaction (HOI) recovery is therefore a key step toward turning human videos into interactive environments for robot learning~\cite{contrack,flashdexretarget}.

Recent advances in visual foundation models \cite{wilor,dynhamr,mint,egoforce,acehand,sam3,chen2026sam} have spurred the development of real-to-sim pipelines that combine depth estimation, hand detection, and object reconstruction for robot manipulation \cite{v2d,dai,roboskill,agile,agentstar}. Yet can these separately developed components jointly recover accurate and temporally consistent hand–object relationships? This question remains insufficiently examined across diverse datasets, leaving researchers to select pipelines through costly trial and error. A systematic benchmark is therefore needed to assess recovery quality, reliability, and efficiency, guiding both practical pipeline selection and future advances in HOI recovery.

We introduce \textbf{\bench{}}, a system-level benchmark for complete \underline{Ego}centric \underline{H}and--\underline{O}bject \underline{I}nteraction \underline{R}ecovery. We emphasize the recovery of hand–object spatial relationships, which capture the interaction beyond the accuracy of either component alone.  Existing benchmarks often evaluate individual components or assume access to object 3D models. \bench{} (Fig.~\ref{fig:teaser}) evaluates the complete recovery process from RGB video and an object name, jointly assessing hand pose, object geometry and motion, and hand–object relative geometry. The benchmark comprises 522 clips from four public datasets with per-frame ground truth, and accounts for failed and missing outputs alongside recovery accuracy over this fixed evaluation set. An additional object-grounded condition provides object masks to isolate downstream recovery from object grounding.

Our evaluation shows that the strengths of individual components do not consistently translate into reliable HOI recovery. Better object reconstruction does not necessarily yield more accurate hand–object relationships, revealing the difficulty of recovering interaction geometry through separate predictions. Recovery quality and availability also favor different systems, so strong performance on successful outputs can obscure frequent failures. These failures span multiple stages, while substantial computational costs further constrain scalability. Exploratory evaluations of agentic systems show partial improvements but leave these limitations unresolved. Taken together, the evaluated pipelines remain insufficient for reliable, scalable HOI reconstruction. These findings motivate HOI-specific foundation models that jointly model hands, objects, and their spatial and temporal relationships.

In summary, our contributions are threefold:
\begin{itemize}
    \item \textbf{A system-level evaluation protocol.}
    We introduce EgoHOIR to evaluate complete HOI recovery from egocentric RGB video, emphasizing hand--object spatial relationships and accounting for failed and missing outputs.

    \item \textbf{A unified evaluation suite.}
    We curate 522 clips from four public datasets with ground truth, standardizing data representations and evaluation procedures for reproducible comparisons across methods and sources.

    \item \textbf{An empirical assessment of current recovery systems.}
    We show that component accuracy does not ensure interaction fidelity, while quality on successful outputs can mask poor coverage. Together with substantial computational costs, these findings expose barriers to scalable recovery and motivate HOI-specific foundation models that jointly capture hands, objects, and their relationships.
\end{itemize}

\section{Related Work}
\label{sec:related}

\paragraph{Learning robot manipulation from human videos.}
Human videos support robot learning through visual representation learning~\cite{r3m}, imitation learning from human demonstrations~\cite{egomimic}, and motion priors for dexterous manipulation~\cite{videodex}.
Recent efforts extend data collection through portable hand--object capture rigs~\cite{dexcap}, large-scale egocentric human video corpora~\cite{egodex}, and paired human--robot videos~\cite{human2robot}.
Physics-aware retargeting further uses simulation to convert human HOI demonstrations into physically feasible robot trajectories through trajectory optimization~\cite{dai} or reinforcement learning~\cite{contrack,flashdexretarget}.
Interaction-preserving retargeting keeps the demonstrated contact relationships intact when transferring human motions to robot hands~\cite{toporetarget}.
This process requires object geometry to construct interactive environments and hand--object trajectories to specify the demonstrated behavior.
When these inputs are recovered from video, reconstruction errors can distort both the simulated scene and the interaction targets, making reliable HOI recovery a critical upstream step for learning dexterous manipulation.
Beyond demonstrations, neural-rendering simulators reconstruct interactive environments from real captures for policy training and evaluation~\cite{splatsim,discoverse,gsplayground}.

\paragraph{Hand--object interaction recovery.}
Hand-focused methods recover 3D hand poses or trajectories from images and videos~\cite{hamer,wilor,dynhamr,mint,egoforce,acehand,vidihand}, without reconstructing the manipulated object.
HOLD~\cite{hold} and BIGS~\cite{bigs} fit implicit surfaces and 3D Gaussians~\cite{kerbl2023splat}, respectively, to monocular interaction videos using rendering supervision and hand--object constraints.
Both require per-sequence optimization and rely on pose initialization.
More recent methods leverage large-model priors to handle occlusion and in-the-wild interactions, through novel-view-synthesis supervision~\cite{magichoi,easyhoi} or feed-forward and splatting-based reconstruction~\cite{hort,ghost}.
A complementary approach assembles specialized pretrained models for hand estimation, depth prediction, object reconstruction, and tracking, followed by alignment and refinement, as in the pipelines used by CHORD~\cite{v2d} and Do as I Do~\cite{dai}.
On the object side, relevant components include neural object fields for tracking and reconstruction~\cite{bundlesdf}, model-free 6D pose estimation~\cite{any6d}, CAD-based zero-shot pose estimation~\cite{sam6d}, and monocular metric-geometry estimation~\cite{kong2026moge}.
Very recently, agentic approaches have begun to leverage the reasoning capabilities of VLM-based agents to coordinate tools, inspect intermediate results, and iteratively revise reconstruction hypotheses.
AGILE~\cite{agile} applies visual feedback to object generation within an HOI recovery pipeline, while AgentSTAR~\cite{agentstar} iteratively refines object shape and pose through analysis by synthesis.

\paragraph{HOI datasets and evaluation protocols.}
Existing HOI datasets provide egocentric recordings with hand and object annotations~\cite{h2o22,fpha18,hoi4d22,hot3d25}.
Recent releases extend these resources to large-scale bimanual activities and task-oriented interactions~\cite{gigahands,oakink2}.
However, existing evaluation protocols do not fully assess complete HOI recovery.
DexYCB~\cite{chao2021dexycb} evaluates hand and object pose estimation as separate tasks.
ARCTIC~\cite{fan2023arctic} measures contact and relative motion, but its reconstruction task uses pre-scanned object models.
HOT3D's reported tracking and pose-estimation experiments similarly supply hand boxes or object models and masks~\cite{hot3d25}.
These settings leave object discovery and geometry recovery partly outside the evaluation.
Our benchmark, EgoHOIR, instead starts from egocentric RGB video and an object name, requiring systems to localize the object, reconstruct its geometry, and recover hand--object motion.
We evaluate both component accuracy and hand--object spatial relationships, while counting missing and failed outputs over a fixed, multi-source evaluation set.

\section{The \bench{} Benchmark}
\label{sec:benchmark}

\begin{figure*}[t]
\centering
\includegraphics[width=\textwidth]{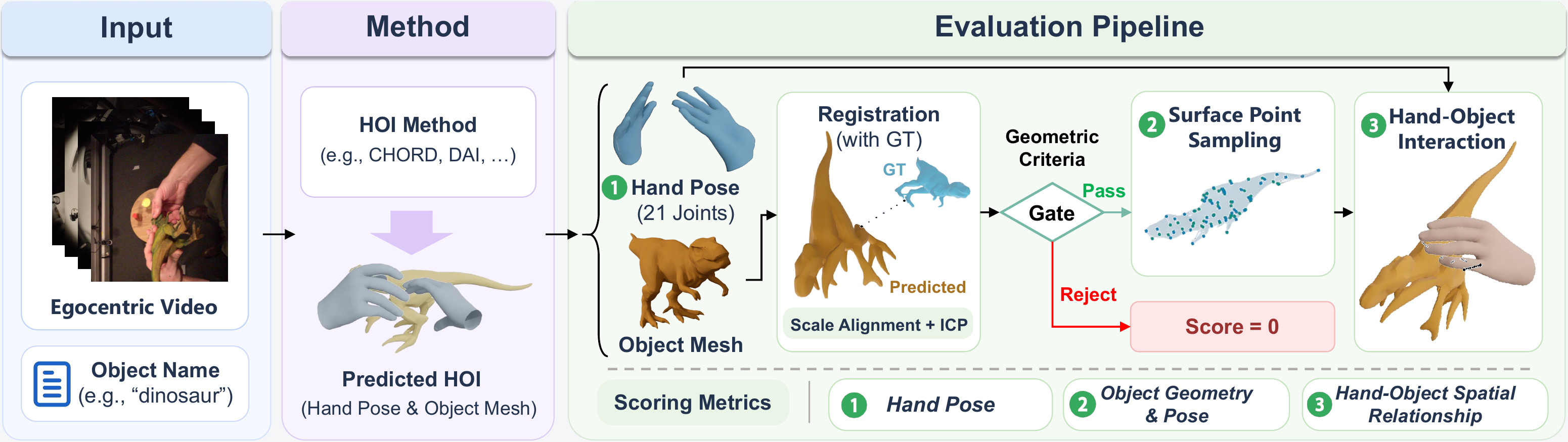}
\caption{\textbf{The \bench{} evaluation pipeline.} Given an egocentric RGB clip and the benchmark-provided object name, a method predicts a complete hand--object trajectory, including hand poses, object poses, and an object mesh. Hand pose is evaluated using 21 joints. For object evaluation, the evaluator performs surface registration with ground-truth geometry and applies a geometric consistency gate. For accepted predictions, surface points sampled from the reference mesh are matched one-to-one with the predicted mesh to evaluate object geometry, pose, and hand--object spatial relationships.}
\label{fig:pipeline}
\end{figure*}

\subsection{Task Definition and Evaluation Settings}
\label{sec:task}

\textbf{Task definition.}
Given an egocentric RGB video $\mathcal{V}=\{I_t\}_{t=1}^{T}$ and a target object name $c$, we evaluate the recovery of object geometry and 3D hand--object motion over the complete clip.
The current version (EgoHOIR-v1) focuses on interactions involving a single rigid object and one or two annotated hands.
We leave extensions to more complex interaction scenarios to future versions.
Predictions comprise an object mesh and per-frame object 6D poses and 3D hand joint positions (Fig.~\ref{fig:pipeline}).
Hand and object predictions must share a metric camera coordinate system and follow the input frame indices, enabling evaluation of both individual components and their spatial relationships.
The evaluation operates entirely in this per-frame camera coordinate system: no world frame, camera trajectory, or SLAM output is assumed, and the accuracy of a system's implicit world recovery is reflected in its camera-space errors.

\textbf{Input settings.}
We consider two input conditions.
The primary \emph{end-to-end} setting provides only the RGB video and object name, requiring the system to localize the target object and recover the complete interaction.
The auxiliary \emph{object-grounded} setting additionally provides per-frame target-object masks to assess downstream recovery with object grounding supplied.
Neither setting provides camera intrinsics or ground-truth 3D object models.
These conditions specify the available inputs without prescribing a particular pipeline architecture or processing order.

\textbf{Evaluation tracks.}
The \emph{hand-only} track evaluates 3D hand recovery and accommodates methods that do not reconstruct objects.
The primary \emph{hand--object} track evaluates complete interaction recovery, jointly assessing hand pose, object geometry and motion, and hand--object spatial relationships.
Input settings determine the information available to a system, whereas tracks determine the outputs being evaluated.
Missing and incomplete predictions are accounted for by the scoring protocol described below.

\subsection{Benchmark Construction}
\label{sec:construction}

\textbf{Dataset selection.}
We select four publicly available HOI datasets that meet the scope and annotation requirements of EgoHOIR-v1: H2O~\cite{h2o22}, FPHA~\cite{fpha18}, HOT3D~\cite{hot3d25}, and HOI4D~\cite{hoi4d22}.
These datasets provide egocentric RGB videos, reference object meshes, and synchronized per-frame 3D hand annotations and object poses, supporting evaluation of single-rigid-object interactions.

\textbf{Clip construction.}
EgoHOIR-v1 contains 522 evaluation clips: 281 from HOT3D, 133 from HOI4D, 60 from H2O, and 48 from FPHA.
Each clip contains up to 150 frames.
We retain HOT3D's published 150-frame clips unchanged.
For the other sources, we extract one 150-frame window starting at the first frame of each selected sequence at its native frame rate, retaining shorter sequences in full.

\textbf{Quality control.}
Every retained clip is individually checked for anchor-frame visibility, target-object identity, and ground-truth validity.
We additionally check object-name prompts for fairness and ensure that recovery systems receive only the inputs permitted by each evaluation setting.
Exceptions and rejected candidates are documented.
Details of these checks are provided in the appendix.

\subsection{Evaluation Protocol and Metrics}
\label{sec:metrics}

\paragraph{Hand Evaluation.}
We evaluate hand recovery using mean per-joint position error (MPJPE), the average Euclidean distance between predicted and ground-truth joint positions, in two forms.
\emph{Global MPJPE} measures absolute joint-position error in each method's declared camera coordinate system; \emph{wrist-relative MPJPE} subtracts the wrist joint first, isolating local hand configuration from absolute placement.
The reported hand-only metrics use method-declared camera-space outputs and root-relative wrist subtraction; ground-truth hand geometry is used only to define the evaluation target and the error---no GT-derived bone-length scale, Procrustes alignment, camera transform, or intrinsics are applied to predictions.
Let $\hat{\mathbf{h}}_j$ and $\mathbf{h}_j$ denote the predicted and ground-truth position of joint $j$, with $j=0$ denoting the wrist.
We report
\begin{align}
\mathrm{MPJPE}_{\mathrm{glob}}
&= \left\langle
\|\hat{\mathbf{h}}_j-\mathbf{h}_j\|_2
\right\rangle, \\
\mathrm{MPJPE}_{\mathrm{rr}}
&= \left\langle
\|(\hat{\mathbf{h}}_j-\hat{\mathbf{h}}_0)
-(\mathbf{h}_j-\mathbf{h}_0)\|_2
\right\rangle,
\end{align}
where $\langle\cdot\rangle$ averages over valid predictions for annotated hands, frames, and the 21 joints.
Missing predictions are accounted for through coverage and aggregate scoring.

\paragraph{Object Evaluation.}
Object geometry and 6D pose are conventionally evaluated separately.
However, predicted meshes may differ from the ground truth in both geometry and local coordinate frame definitions, making direct pose comparison unreliable.
Even an accurate pose estimate does not guarantee correct object placement when the reconstructed geometry is inaccurate.
We therefore use corresponding surface points as a unified basis for evaluating object geometry and pose, measuring the reconstructed object surface and its spatial relationships throughout the clip.

\textbf{Geometric registration and gating.}
We first check the validity of the predicted object mesh and poses.
For valid predictions, both meshes are placed in the camera coordinate system at the designated anchor frame.
We estimate the registration transformation using principal-axis initialization, a bounded search over object-local anisotropic scales, and trimmed iterative closest point (ICP) registration, retaining the closest 85\% of correspondences.
We then apply a geometric consistency gate based on Chamfer distance (CD), bidirectional 95th-percentile surface distance (H95), and bidirectional surface coverage.
A prediction passes only if CD $\leq 5$\,mm, H95 $\leq 10$\,mm, and coverage within 10\,mm $\geq 95\%$.
These criteria reject reconstructions whose geometry is too inaccurate for reliable surface-point correspondences.
Predictions that fail validation or gating receive zero credit in the hand--object track.
Registration is used only for geometric validation and correspondence establishment; it does not alter the predictions used for accuracy evaluation.
Further details are provided in the appendix.

\textbf{Surface point correspondence.}
For each object, we sample $K=50$ reference points from the ground-truth mesh using farthest-point sampling with a fixed seed, ensuring a consistent set of evaluation points across methods.
Using the registration at the anchor frame, we establish one-to-one correspondences between these reference points and the predicted surface through Hungarian matching.
The corresponding points are then transformed into the camera frame using their respective per-frame object poses, without applying the registration transformation to the predicted geometry.
Further details of the correspondence procedure are provided in the appendix.

\textbf{Object geometry and pose metrics.}
Let $\mathbf{x}_{t,i}$ and $\hat{\mathbf{x}}_{t,i}$ denote corresponding ground-truth and predicted surface points in the camera frame at time $t$.
We define $\Delta\mathbf{x}_{t,ij}=\mathbf{x}_{t,i}-\mathbf{x}_{t,j}$ as the displacement vector between two surface points within the same frame, and similarly for the prediction.
We compute three complementary errors:
\begin{align}
D_N &=
\left\langle
\|\hat{\mathbf{x}}_{t,i}-\mathbf{x}_{t,i}\|_2
\right\rangle_{t,i}, \\
D_V &=
\left\langle
\|\Delta\hat{\mathbf{x}}_{t,ij}-\Delta\mathbf{x}_{t,ij}\|_2
\right\rangle_{t,i<j}, \\
D_L &=
\left\langle
\big|
\|\Delta\hat{\mathbf{x}}_{t,ij}\|_2
-\|\Delta\mathbf{x}_{t,ij}\|_2
\big|
\right\rangle_{t,i<j}.
\end{align}
Here, $\langle\cdot\rangle$ denotes averaging over all frames and surface points, or unordered point pairs for $D_V$ and $D_L$.
$D_N$ measures the absolute positioning of the object surface, capturing both geometry and pose errors.
$D_V$ compares relative displacement vectors, making it invariant to translation but sensitive to orientation and shape errors.
$D_L$ compares pairwise distances, measuring shape consistency independently of the object's position and orientation.
Together, these metrics evaluate object geometry and pose throughout the recovered trajectory.

\paragraph{Hand--Object Interaction Evaluation.}
We evaluate the spatial relationships between the recovered hand and object.
Let $j$ index all 21 hand joints and $i$ index all sampled object surface points.
At frame $t$, define their relative displacement as
$\mathbf{g}_{t,j,i}=\mathbf{h}_{t,j}-\mathbf{x}_{t,i}$,
and similarly $\hat{\mathbf{g}}_{t,j,i}$ for the prediction.
We compute two errors:
\begin{align}
D_{HO,V} &=
\left\langle
\|\hat{\mathbf{g}}_{t,j,i}-\mathbf{g}_{t,j,i}\|_2
\right\rangle, \\
D_{HO,L} &=
\left\langle
\big|
\|\hat{\mathbf{g}}_{t,j,i}\|_2
-\|\mathbf{g}_{t,j,i}\|_2
\big|
\right\rangle,
\end{align}
averaged over frames, annotated hands, joints, and surface points.
$D_{HO,V}$ measures errors in relative displacement vectors, while $D_{HO,L}$ measures errors in relative distances.
Both metrics use the delivered hand and object trajectories directly, assessing their spatial consistency rather than either component independently.

\paragraph{Coverage and Aggregate Scoring.}
Evaluating only valid predictions can overestimate performance by ignoring missing or failed reconstructions.
We therefore account for both prediction coverage and recovery quality.
Both tracks are evaluated over a fixed set of $N$ clips.
The official score is $S=\frac{1}{N}\sum_{i=1}^{N}A_iQ_i$, where $A_i$ represents prediction availability and $Q_i$ measures recovery quality.

For each clip $i$ and metric $k$, we convert the error $e_{i,k}$ into a normalized accuracy using $\max(0,1-e_{i,k}/T_k)$, where $T_k$ is the metric-specific threshold.
For the hand-only track, $A_i$ is the fraction of annotated hand-frame instances with valid predictions, while $Q_i$ averages the normalized accuracies of $\mathrm{MPJPE}_{\mathrm{glob}}$ and $\mathrm{MPJPE}_{\mathrm{rr}}$, with thresholds of 300 and 100\,mm, respectively.
In this track, clips are weighted by their number of annotated hand-frame instances, yielding $S=\sum_i E_i A_i Q_i/\sum_i E_i$, where $E_i$ denotes the number of annotated hand-frame instances in clip $i$.
For the hand--object track, $A_i$ indicates valid object prediction and successful geometric gating, while $Q_i$ averages the normalized accuracies of the five object and interaction metrics ($D_N$, $D_V$, $D_L$, $D_{HO,V}$, and $D_{HO,L}$), with respective thresholds of $(450,200,50,400,350)$\,mm. Missing interaction outputs receive zero interaction accuracy, retaining all five terms in $Q_i$. The Pass rate measures acceptance by this reference-based geometric gate, rather than error-free
recovery or readiness for downstream simulation.

We additionally report availability $a=\frac{1}{N}\sum_i A_i$ and conditional quality $q=\frac{\sum_i A_i Q_i}{\sum_i A_i}$, with clips weighted by $E_i$ in the hand-only track.
The overall score can thus be expressed as $S=aq$.
By averaging over all evaluation clips, our scoring protocol penalizes missing predictions and geometric failures.
Further scoring details are provided in the appendix.

\section{Experimental Evaluation}
\label{sec:experiments}

We evaluate how reliably current methods recover complete hand--object
interactions from egocentric video, where they fail, and how much computation
recovery requires. The main comparison covers the full 522-clip EgoHOIR corpus;
component-level and agentic analyses provide complementary diagnostics.
Unless otherwise noted, we follow the evaluation protocol in Sec.~3:
missing or inadmissible outputs remain in the fixed evaluation population,
and each geometric error is reported only for admitted clips with a usable output for that metric.

\subsection{Evaluated Systems and Setup}
\label{sec:exp_setup}

We evaluate ten systems across three groups. \emph{Hand-only estimators}
(WiLoR~\cite{wilor}, Dyn-HaMR~\cite{dynhamr}, MINT~\cite{mint}, EgoForce~\cite{egoforce}, and ACE-Ego-Hand~\cite{acehand}) recover hand trajectories
without producing object geometry; they help distinguish hand-recovery
limitations from failures of the complete pipeline. \emph{Complete recovery
pipelines} (CHORD~\cite{v2d} and Do as I Do~\cite{dai}, abbreviated DAI) recover both hands and
objects. CHORD combines object grounding, segmentation,
reconstruction and tracking, and a hand-estimation backend. DAI similarly
assembles text-guided object segmentation and mesh completion with hand-pose
estimation. \emph{Agentic systems} are evaluated through smaller-scale probes. RoboSkills~\cite{roboskill} and AGILE~\cite{agile} are evaluated on a fixed 80-clip subset due to their high inference costs.
AgentSTAR~\cite{agentstar} is evaluated separately on an object-only diagnostic.
Further details of the evaluated methods and their configurations are provided in the appendix.

Both complete pipelines are tested in the \emph{end-to-end} (e2e)
condition and the diagnostic \emph{object-grounded} (og) condition defined in
Sec.~3. We report the two conditions separately, using end-to-end evaluation to assess complete recovery and object-grounded evaluation to diagnose downstream performance independently of object grounding.

\subsection{Hand Recovery}
\label{sec:hand_recovery}

We first evaluate hand recovery independently of object reconstruction, comparing five standalone hand estimators and the hand components of CHORD and DAI on all clips.
Table~\ref{tab:handonly} reports global and wrist-relative MPJPE, prediction coverage, and a coverage-aware Hand Score.

\begin{table}[t]
\caption{\textbf{Hand recovery results on 522 clips.}
Coverage measures the percentage of hand-frame annotations
with valid predictions across all clips.
MPJPE values are in mm.
Score combines accuracy and coverage over annotated hand-frame instances, assigning zero to missing predictions.}
\label{tab:handonly}
\centering
\footnotesize
\setlength{\tabcolsep}{2.25pt}
\begin{tabular*}{\linewidth}{@{\extracolsep{\fill}}lcccc@{}}
\toprule
Method & Coverage (\%) $\uparrow$
& $\mathrm{MPJPE}_{\mathrm{glob}}$ $\downarrow$
& $\mathrm{MPJPE}_{\mathrm{rr}}$ $\downarrow$
& Score $\uparrow$ \\
\midrule
\multicolumn{5}{@{}l}{\emph{Complete pipelines}} \\
DAI e2e   & 96.5 & 151.4 & 28.1 & \textbf{0.59} \\
CHORD e2e & 86.9 & 466.4 & 73.5 & 0.25 \\
\midrule
\multicolumn{5}{@{}l}{\emph{Hand-only estimators}} \\
Dyn-HaMR     & 89.4 & 376.7 & \textbf{26.8} & 0.49 \\
WiLoR        & 90.0 & 167.9 & 39.0 & 0.47 \\
MINT         & \textbf{97.0} & 215.0 & 55.8 & 0.39 \\
ACE-Ego-Hand & 59.8 & \textbf{116.9} & 40.6 & 0.37 \\
EgoForce     & 86.2 & 214.6 & 70.8 & 0.31 \\
\bottomrule
\end{tabular*}
\end{table}

\begin{figure}[t]
\centering
\includegraphics[width=0.9\linewidth]{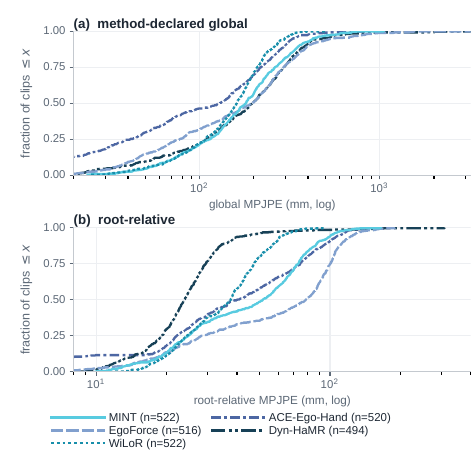}
\caption{\textbf{Hand recovery error distributions.}
Empirical cumulative distributions of mean per-joint position error (MPJPE) for five hand estimators: (a) global MPJPE and (b) wrist-relative MPJPE. Each curve shows the fraction of clips with valid hand predictions whose errors fall below a given threshold. Missing hand-frame predictions are reflected separately in the coverage reported in Table~\ref{tab:handonly}. Curves farther left indicate better accuracy. Both horizontal axes use a logarithmic scale.
}
\label{fig:ecdf}
\end{figure}

The results reveal distinct trade-offs between accuracy and coverage.
ACE-Ego-Hand achieves the lowest global MPJPE (116.9\,mm) but covers only 59.8\% of required annotations, while Dyn-HaMR achieves the lowest wrist-relative error (26.8\,mm) despite substantially larger global MPJPE (376.7\,mm).
These differences are also reflected in Fig.~\ref{fig:ecdf}.
DAI obtains the highest overall Hand Score (0.592).
Notably, DAI also outperforms CHORD in both global (151.4 vs.\ 466.4\,mm) and wrist-relative (28.1 vs.\ 73.5\,mm) accuracy.
The two pipelines use their own internal hand-estimation backends rather than a shared hand detector, so this gap reflects the choice and integration of the hand model within each pipeline.
This difference provides useful context for the full hand--object evaluation in the next section, where interaction quality depends on the accuracy of both recovered hands and objects.

\subsection{Full Hand--Object Recovery}
\label{sec:exp_full}

\begin{figure}[t]
\centering
\includegraphics[width=0.7\linewidth]{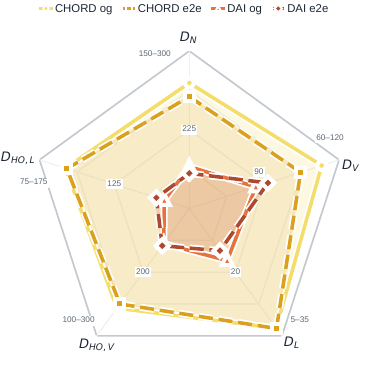}
\caption{\textbf{Error metrics across four conditions.}
Five error metrics for CHORD and DAI under end-to-end (e2e) and object-grounded (og) conditions.
Smaller radii indicate lower errors. Each axis is linear and spans a round interval that contains the four means ($D_N$ 150--300\,mm, $D_V$ 60--120\,mm, $D_L$ 5--35\,mm, $D_{HO,V}$ 100--300\,mm, $D_{HO,L}$ 75--175\,mm), labelled beside the axis, with the midpoint on the half ring; the centre is therefore not zero.
Exact means are listed in Table~\ref{tab:main_522_metrics}.}
\label{fig:fp_metrics}
\end{figure}

We evaluate CHORD and DAI on all clips under end-to-end and object-grounded conditions.
Table~\ref{tab:main_522_metrics} reports recovery accuracy and availability, Fig.~\ref{fig:fp_metrics} compares error profiles, and Table~\ref{tab:main_522_accounting} summarizes pipeline-stage failures.

\begin{table}[t]
\caption{\textbf{Full hand--object recovery on 522 clips.}
Pass is the object geometric gate pass rate.
Object errors (mm) and $q$ average over all gate passes, while $S$ accounts for all 522 clips.
CHORD e2e/og has 5/8 gate-passing clips without usable interaction outputs: both interaction accuracies score zero in $q$ and $S$, while interaction-error means use only 270/323 clips (DAI: 127/330).}
\label{tab:main_522_metrics}
\centering
\footnotesize
\setlength{\tabcolsep}{0.6pt}
\begin{tabular}{@{}lcccccccc@{}}
\toprule
& & \multicolumn{3}{c}{Object (mm) $\downarrow$}
& \multicolumn{2}{c}{Hand--Object (mm) $\downarrow$} & & \\
\cmidrule(lr){3-5}\cmidrule(lr){6-7}
Method & Pass (\%)
& $D_N$ & $D_V$ & $D_L$
& $D_{\mathrm{HO},V}$ & $D_{\mathrm{HO},L}$
& $q$ $\uparrow$ & $S$ $\uparrow$ \\
\midrule
\multicolumn{9}{@{}l}{\emph{End-to-end (official)}} \\
CHORD
& 52.7 & 256.6 & 104.6 & 33.2
& 249.9 & 156.8 & 0.51 & \textbf{0.27} \\
DAI
& 24.3 & \textbf{183.5} & 91.5 & \textbf{14.9}
& 158.5 & 97.0
& \textbf{0.65} & 0.16 \\
\midrule
\multicolumn{9}{@{}l}{\emph{Object-grounded (diagnostic)}} \\
DAI
& 63.2 & 189.8 & \textbf{86.6} & 17.3
& \textbf{155.2} & \textbf{91.7} & \textbf{0.65} & \textbf{0.41} \\
CHORD
& \textbf{63.4} & 269.6 & 113.0 & 33.2
& 256.3 & 157.6 & 0.50 & 0.32 \\
\bottomrule
\end{tabular}
\end{table}

\begin{table}[t]
\caption{\textbf{Recovery outcomes across 522 clips.}
Grounding: object-entry failures before reconstruction;
Reg./gate: registration, geometric-gate, or scale-check rejections;
Execution: method-side execution failures;
Pass: object geometric gate pass rate, including clips without usable interaction outputs (Table~\ref{tab:main_522_metrics}).}
\label{tab:main_522_accounting}
\centering
\footnotesize
\setlength{\tabcolsep}{4pt}
\begin{tabular}{@{}lcccc@{}}
\toprule
& \multicolumn{3}{c}{Failed} & \\
\cmidrule(lr){2-4}
Method & Grounding & Reg./gate & Execution & Pass (\%) \\
\midrule
CHORD e2e & 92 & 137 & 18 & 52.7 \\
DAI e2e   & 290 & 62 & 43 & 24.3 \\
\midrule
DAI og    & 0 & 172 & 20 & 63.2 \\
CHORD og  & 0 & 173 & 18 & \textbf{63.4} \\
\bottomrule
\end{tabular}
\end{table}

\textbf{Availability and quality favor different systems.}
Under the official end-to-end condition, CHORD passes the object geometric gate on 275 of 522 clips, compared with 127 for DAI, achieving a higher overall score $S$ (0.270 vs.\ 0.157).
However, DAI achieves higher conditional quality $q$ (0.645 vs.\ 0.512) on its accepted clips.
This distinction highlights the importance of evaluating both availability and recovery quality: a system may perform well on successfully recovered clips while failing to recover a large fraction of the benchmark.

\begin{figure}[t]
\centering
\includegraphics[width=\linewidth]{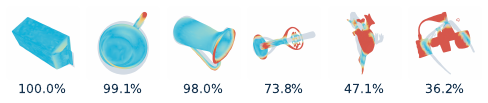}
\caption{\textbf{Object mesh recovery and registration: examples that pass or fail the geometric gate.}
The first three examples pass the gate; the last three fail.
Blue marks regions close to the ground-truth surface after registration, and red marks regions farther away; distances above 10\,mm are all shown in red.
The percentage below each panel is the bidirectional surface coverage at the 10\,mm tolerance, decreasing from left to right.}
\label{fig:gate_strip}
\end{figure}

\textbf{Failure and rejection patterns differ across pipelines.}
Table~\ref{tab:main_522_accounting} explains the difference in availability.
Under the end-to-end condition, DAI fails at object grounding on 290 clips, accounting for 73\% of its unsuccessful clips, compared with 92 for CHORD (37\% of its 247 unsuccessful clips).
With benchmark-provided object masks, DAI's accepted count increases from 127 to 330, but 192 clips are still not accepted: 172 produce an output that is rejected during registration or geometric gating, and 20 produce no output.
Thus, object grounding is a major bottleneck for DAI, while downstream reconstruction remains challenging even with grounding provided.
Grounding failures may partly reflect difficulties in resolving instance-specific object names with open-vocabulary detectors and segmenters.
Among end-to-end clips with an object output, the share rejected during registration or geometric gating is similar for the two pipelines (62 of 189 for DAI and 137 of 412 for CHORD).
Fig.~\ref{fig:gate_strip} illustrates the rejected registrations: a rigid-motion fit to the registered surfaces yields median corrections of only 0.4$^\circ$ in rotation and 0.9\,mm in translation, suggesting that the remaining geometric discrepancies often cannot be resolved by rigid alignment alone.
In contrast, CHORD loses fewer clips to grounding (92) but more to registration or geometric gating (137), and its accepted count rises from 275 to 331 with object grounding.
These results reveal distinct failure patterns across the two pipelines.

\textbf{Object accuracy does not guarantee interaction accuracy.}
Across the four conditions, even on accepted clips whose object-position error is below the median, the median interaction-vector error is 77--134\,mm.
The error profiles in Fig.~\ref{fig:fp_metrics} further show that no system--condition pair performs best across all metrics.
These findings highlight the need to evaluate hand--object relative geometry rather than object accuracy alone.

\subsection{Agentic-Recovery Probes}
\label{sec:exp_agentic}

We evaluate RoboSkills and AGILE on a fixed 80-clip subset (20 clips per source), using CHORD and DAI as end-to-end references.
In Table~\ref{tab:agentic}, AGILE achieves the highest object geometric gate pass rate (57/80, 71.3\%) and overall score ($S=0.373$) among the evaluated systems on this subset, while RoboSkills has the lowest conditional hand--object errors ($D_{HO,V}=124.1$\,mm, $D_{HO,L}=60.6$\,mm) on its gate-passing clips, with 25/80 clips passing the gate.

\begin{table}[t]
\caption{\textbf{Agentic recovery on 80 clips.}
CHORD and DAI serve as end-to-end baselines.
Pass denotes the percentage of gate-accepted clips;
errors (mm) are averaged over gate-passing clips with usable outputs for the corresponding metric,
while $S$ is computed over all 80 clips.}
\label{tab:agentic}
\centering
\footnotesize
\setlength{\tabcolsep}{1.5pt}
\begin{tabular}{@{}lccccccc@{}}
\toprule
& & \multicolumn{3}{c}{Object (mm) $\downarrow$}
& \multicolumn{2}{c}{HO (mm) $\downarrow$} & \\
\cmidrule(lr){3-5}\cmidrule(lr){6-7}
Method & Pass (\%)
& $D_N$ & $D_V$ & $D_L$
& $D_{\mathrm{HO},V}$ & $D_{\mathrm{HO},L}$
& $S$ $\uparrow$ \\
\midrule
AGILE
& \textbf{71.3} & 220.0 & 112.4 & 26.1
& 308.3 & 232.3 & \textbf{0.37} \\
CHORD e2e
& 58.8 & 191.3 & \textbf{90.6} & 19.9
& 222.6 & 138.8 & 0.35 \\
RoboSkills
& 31.3 & \textbf{122.1} & 96.3 & \textbf{14.9}
& \textbf{124.1} & \textbf{60.6} & 0.22 \\
DAI e2e
& 20.0 & 179.2 & 94.5 & 18.7
& 151.8 & 97.9 & 0.13 \\
\bottomrule
\end{tabular}
\end{table}

Both agentic systems incur high computational costs (Fig.~\ref{fig:runtime}).
On 14 matched clips, RoboSkills' agentic refinement reduces $D_{HO,V}$ from 157.3 to 141.8\,mm and $D_{HO,L}$ from 79.8 to 65.9\,mm, showing a modest additional benefit on this matched set.

AgentSTAR is evaluated separately because it produces sparse object poses without hand trajectories.
On a 20-clip object-only subset, its median relative-displacement error is $D_V=25.4$\,mm under a keyframe-based evaluation, as detailed in the appendix.
This metric is sensitive to both orientation and shape; the difference between keyframe-based and full-sequence evaluation precludes direct ranking against the pipelines.

\subsection{Computational Efficiency}
\label{sec:exp_runtime}

\begin{figure}[t]
\centering
\includegraphics[width=0.85\linewidth]{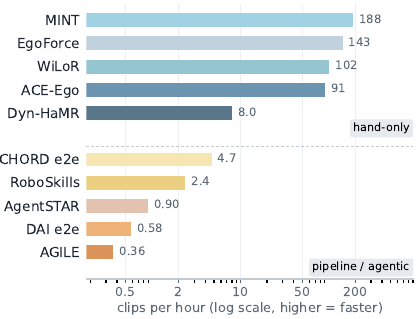}
\caption{\textbf{Computational efficiency.}
Throughput in clips per hour (log scale), measured from per-clip wall-clock time on one NVIDIA RTX 5090 GPU.}
\label{fig:runtime}
\end{figure}

Figure~\ref{fig:runtime} compares the computational efficiency of evaluated systems on the same NVIDIA RTX 5090 workstation.
Hand-only estimators process 8--188 clips per hour, whereas complete recovery pipelines and agentic systems are substantially slower.
For example, CHORD processes 4.7 clips per hour, while DAI and AGILE process only 0.58 and 0.36, respectively.
These results highlight computational efficiency as another major bottleneck for scaling hand--object recovery to large video collections.

\section{Discussion}
\label{sec:discussion}

\textbf{From component accuracy to end-to-end reliability.}
Our evaluation reveals a substantial gap between component-level progress and reliable end-to-end hand--object interaction recovery. Under the end-to-end setting, neither pipeline evaluated on the full corpus passes the geometric validity gate on more than 275 of 522 clips (Table~\ref{tab:main_522_accounting}). Even among valid predictions, mean interaction errors remain on the order of tens of centimeters, making it difficult to reliably recover contact relationships and fine-grained hand--object interactions. Complete pipelines also incur considerably higher computational costs than standalone hand estimators (Figure~\ref{fig:runtime}). These findings highlight that the accuracy of individual components does not necessarily translate into reliable HOI recovery.
Taken together, these limitations suggest that existing methods are not yet accurate, reliable, or efficient enough to support scalable real-to-sim data generation for dexterous robot manipulation learning.

\textbf{Toward joint hand--object recovery.}
One promising direction is joint hand--object recovery. Independently estimated hand and object trajectories may each appear plausible while remaining inconsistent in their relative geometry. Future methods could explicitly model this coupling through joint estimation, interaction-aware optimization, or geometric refinement, rather than simply combining separately recovered components. The goal is to recover not only accurate hands and objects, but also their spatial and temporal relationships.

\textbf{Toward reliable and efficient recovery pipelines.}
Another direction is to improve the reliability of the recovery pipeline itself. Our failure analysis identifies errors in object grounding, registration, and execution that may be detectable and recoverable through verification, re-grounding, retries, or targeted refinement. Agentic orchestration offers one possible framework for coordinating these operations. Our probes show a gain in availability and in the overall score on the evaluated subset, but substantial computational costs remain. Ultimately, future systems should be evaluated under consistent end-to-end input conditions, considering availability, interaction quality, and computational efficiency together.

\section{Limitations}
\label{sec:limitations}

\bench{} represents a first step toward comprehensive benchmarking of egocentric hand--object interaction recovery. First, the current benchmark focuses on interactions with a single rigid object. Future extensions could include articulated objects, multi-object manipulation, and more complex interaction scenarios. Second, the benchmark covers only four existing data sources. Incorporating in-the-wild egocentric videos with diverse lighting, backgrounds, and occlusions would improve coverage of real-world conditions, although obtaining accurate ground truth remains challenging. Finally, our agentic evaluation is limited to small subsets due to computational cost, and larger-scale studies are needed to validate these findings.

Beyond broader coverage, future work could incorporate contact fidelity, physical plausibility, and downstream robot learning performance into the evaluation. These extensions would enable more comprehensive and fair comparisons, revealing how different methods trade off recovery quality, reliability, and efficiency. Ultimately, we envision \bench{} as an evolving benchmark that helps researchers select recovery methods best suited to their robot manipulation learning tasks.

\section{Conclusion}
\label{sec:conclusion}

We introduce \bench{}, the first system-level benchmark, to our knowledge, for complete hand--object interaction recovery from egocentric video. Evaluating 522 clips across four data sources, \bench{} measures hand and object reconstruction, their relative geometry, and prediction availability. Our results reveal substantial limitations in recovery coverage, interaction accuracy, and computational efficiency, highlighting the gap between current methods and scalable real-to-simulation data generation for dexterous robot learning. We hope \bench{} will guide the development and selection of more reliable, accurate, and efficient recovery methods. The evaluation code, scoring pipeline, and public leaderboard will be released upon publication.

\clearpage
\section*{LLM Usage Statement}
ChatGPT and Codex were used to assist with experiment scripting, data processing and organization, manuscript organization, language polishing, LaTeX formatting, and consistency checks. All AI-assisted content and code were reviewed and verified by the authors, who take full responsibility for the scientific content and experimental results.

{
    \small
    \bibliographystyle{ieeenat_fullname}
    \bibliography{main}

\begin{thebibliography}{53}
\providecommand{\natexlab}[1]{#1}
\providecommand{\url}[1]{\texttt{#1}}
\expandafter\ifx\csname urlstyle\endcsname\relax
  \providecommand{\doi}[1]{doi: #1}\else
  \providecommand{\doi}{doi: \begingroup \urlstyle{rm}\Url}\fi

\bibitem[Aboukhadra et~al.(2026)]{ghost}
Ahmed~Tawfik Aboukhadra et~al.
\newblock {GHOST}: Fast category-agnostic hand-object interaction reconstruction from {RGB} videos using gaussian splatting.
\newblock \emph{arXiv preprint arXiv:2603.18912}, 2026.

\bibitem[Banerjee et~al.(2025)Banerjee, Shkodrani, Moulon, et~al.]{hot3d25}
Prithviraj Banerjee, Sindi Shkodrani, Pierre Moulon, et~al.
\newblock {HOT3D}: Hand and object tracking in 3d from egocentric multi-view videos.
\newblock In \emph{IEEE Conf. Comput. Vis. Pattern Recog.}, 2025.

\bibitem[Carion et~al.(2025)Carion, Gustafson, Hu, et~al.]{sam3}
Nicolas Carion, Laura Gustafson, Yuan-Ting Hu, et~al.
\newblock {SAM 3}: Segment anything with concepts.
\newblock \emph{arXiv preprint arXiv:2511.16719}, 2025.

\bibitem[Chao et~al.(2021)]{chao2021dexycb}
Yu-Wei Chao et~al.
\newblock {DexYCB}: A benchmark for capturing hand grasping of objects.
\newblock In \emph{IEEE Conf. Comput. Vis. Pattern Recog.}, 2021.

\bibitem[Chen et~al.(2026)Chen, Chu, Gleize, Liang, Sax, Tang, Wang, Guo, Hardin, Li, et~al.]{chen2026sam}
Xingyu Chen, Fu-Jen Chu, Pierre Gleize, Kevin~J Liang, Alexander Sax, Hao Tang, Weiyao Wang, Michelle Guo, Thibaut Hardin, Xiang Li, et~al.
\newblock {SAM 3D}: {3DFY} anything in images.
\newblock In \emph{Proceedings of the IEEE/CVF Conference on Computer Vision and Pattern Recognition}, pages 7220--7232, 2026.

\bibitem[Chen et~al.(2025)Chen, Potamias, Chen, and Schmid]{hort}
Zerui Chen, Rolandos~Alexandros Potamias, Shizhe Chen, and Cordelia Schmid.
\newblock {HORT}: Monocular hand-held objects reconstruction with transformers.
\newblock In \emph{Int. Conf. Comput. Vis.}, 2025.

\bibitem[Fan et~al.(2024)Fan, Parelli, Kadoglou, Chen, Kocabas, Black, and Hilliges]{hold}
Zicong Fan, Maria Parelli, Maria~Eleni Kadoglou, Xu Chen, Muhammed Kocabas, Michael~J. Black, and Otmar Hilliges.
\newblock {HOLD}: Category-agnostic {3D} reconstruction of interacting hands and objects from video.
\newblock In \emph{IEEE Conf. Comput. Vis. Pattern Recog.}, 2024.

\bibitem[Fan et~al.(2023)]{fan2023arctic}
Zicong Fan et~al.
\newblock {ARCTIC}: A dataset for dexterous bimanual hand-object manipulation.
\newblock In \emph{IEEE Conf. Comput. Vis. Pattern Recog.}, 2023.

\bibitem[Feng et~al.(2026)Feng, Leung, Wang, Yang, Qi, and Culbertson]{regrind}
Yunhai Feng, Natalie Leung, Jiaxuan Wang, Lujie Yang, Haozhi Qi, and Preston Culbertson.
\newblock A minimalist retargeting-guided reinforcement learning recipe for dexterous manipulation.
\newblock In \emph{Conf. Robot Learn.}, 2026.

\bibitem[Fu et~al.(2025)Fu, Zhang, Jiang, et~al.]{gigahands}
Rao Fu, Dingxi Zhang, Alex Jiang, et~al.
\newblock {GigaHands}: A massive annotated dataset of bimanual hand activities.
\newblock In \emph{IEEE Conf. Comput. Vis. Pattern Recog.}, 2025.

\bibitem[Garcia-Hernando et~al.(2018)]{fpha18}
Guillermo Garcia-Hernando et~al.
\newblock First-person hand action benchmark with {RGB-D} videos and 3d hand pose annotations.
\newblock In \emph{IEEE Conf. Comput. Vis. Pattern Recog.}, 2018.

\bibitem[Hoque et~al.(2026)Hoque, Huang, Yoon, Sivapurapu, and Zhang]{egodex}
Ryan Hoque, Peide Huang, David~J. Yoon, Mouli Sivapurapu, and Jian Zhang.
\newblock {EgoDex}: Learning dexterous manipulation from large-scale egocentric video.
\newblock In \emph{Int. Conf. Learn. Represent.}, 2026.

\bibitem[Jia et~al.(2025)Jia, Wang, Dong, et~al.]{discoverse}
Yufei Jia, Guangyu Wang, Yuhang Dong, et~al.
\newblock {DISCOVERSE}: Efficient robot simulation in complex high-fidelity environments.
\newblock In \emph{IEEE/RSJ Int. Conf. Intell. Robots Syst.}, 2025.

\bibitem[Jia et~al.(2026)Jia, Zhang, Zhang, et~al.]{gsplayground}
Yufei Jia, Heng Zhang, Ziheng Zhang, et~al.
\newblock {GS-Playground}: A high-throughput photorealistic simulator for vision-informed robot learning.
\newblock In \emph{Robotics: Science and Systems}, 2026.

\bibitem[Kareer et~al.(2025)Kareer, Patel, Punamiya, Mathur, Cheng, Wang, Hoffman, and Xu]{egomimic}
Simar Kareer, Dhruv Patel, Ryan Punamiya, Pranay Mathur, Shuo Cheng, Chen Wang, Judy Hoffman, and Danfei Xu.
\newblock {EgoMimic}: Scaling imitation learning via egocentric video.
\newblock In \emph{IEEE Int. Conf. Robot. Autom.}, 2025.

\bibitem[Kerbl et~al.(2023)Kerbl, Kopanas, Leimk{\"u}hler, and Drettakis]{kerbl2023splat}
Bernhard Kerbl, Georgios Kopanas, Thomas Leimk{\"u}hler, and George Drettakis.
\newblock {3D} gaussian splatting for real-time radiance field rendering.
\newblock \emph{ACM Trans. Graph.}, 42\penalty0 (4), 2023.

\bibitem[Kong et~al.(2026)Kong, Li, Wang, Xu, Yao, Xiang, and Yang]{kong2026moge}
Lingyu Kong, Ruicheng Li, Ruicheng Wang, Sicheng Xu, Chengtang Yao, Jianfeng Xiang, and Jiaolong Yang.
\newblock Moge-3: Fine-detail monocular geometry estimation with self-guided sparse volumetric refinement.
\newblock In \emph{Adv. Neural Inform. Process. Syst.}, 2026.

\bibitem[Kwon et~al.(2021)Kwon, Tekin, St{\"u}hmer, Bogo, and Pollefeys]{h2o22}
Taein Kwon, Bugra Tekin, Jan St{\"u}hmer, Federica Bogo, and Marc Pollefeys.
\newblock {H2O}: Two hands manipulating objects for first person interaction recognition.
\newblock In \emph{Proceedings of the IEEE/CVF International Conference on Computer Vision (ICCV)}, pages 10138--10148, 2021.

\bibitem[Lee et~al.(2026)Lee, Kim, Hwang, Oh, Kim, Lee, Nahrendra, Choo, and Lee]{flashdexretarget}
Kyungmin Lee, Sibeen Kim, Dongyoon Hwang, Yoonsang Oh, Donghu Kim, Youngdo Lee, I~Made~Aswin Nahrendra, Jaegul Choo, and Hojoon Lee.
\newblock {FlashDexRetarget}: Accelerating dexterous manipulation data generation through multi-motion retargeting.
\newblock \emph{arXiv preprint arXiv:2610.01849}, 2026.

\bibitem[Lee et~al.(2025)Lee, Wen, Kang, et~al.]{any6d}
Taeyeop Lee, Bowen Wen, Minjun Kang, et~al.
\newblock {Any6D}: Model-free {6D} pose estimation of novel objects.
\newblock In \emph{IEEE Conf. Comput. Vis. Pattern Recog.}, 2025.

\bibitem[Li et~al.(2025)Li, Li, Liu, Li, and Huang]{maniptrans}
Kailin Li, Puhao Li, Tengyu Liu, Yuyang Li, and Siyuan Huang.
\newblock {ManipTrans}: Efficient dexterous bimanual manipulation transfer via residual learning.
\newblock In \emph{IEEE Conf. Comput. Vis. Pattern Recog.}, 2025.

\bibitem[Liang et~al.(2026)Liang, Peng, Qiu, and Wang]{contrack}
Yutong Liang, Quanquan Peng, Ri-Zhao Qiu, and Xiaolong Wang.
\newblock {ConTrack}: Constrained hand motion tracking with adaptive trade-off control.
\newblock In \emph{Eur. Conf. Comput. Vis.}, 2026.

\bibitem[Lin et~al.(2024)Lin, Liu, Lu, and Jia]{sam6d}
Jiehong Lin, Lihua Liu, Dekun Lu, and Kui Jia.
\newblock {SAM-6D}: Segment anything model meets zero-shot {6D} object pose estimation.
\newblock In \emph{IEEE Conf. Comput. Vis. Pattern Recog.}, 2024.

\bibitem[Liu et~al.(2025)Liu, Long, Yang, et~al.]{easyhoi}
Yumeng Liu, Xiaoxiao Long, Zemin Yang, et~al.
\newblock {EasyHOI}: Unleashing the power of large models for reconstructing hand-object interactions in the wild.
\newblock In \emph{IEEE Conf. Comput. Vis. Pattern Recog.}, 2025.

\bibitem[Liu et~al.(2026)Liu, Wang, Li, et~al.]{acehand}
Yufei Liu, Xixi Wang, Hao Li, et~al.
\newblock {ACE-Ego-Hand}: Repurposing video diffusion models for occlusion-robust egocentric {3D} hand motion recovery.
\newblock \emph{arXiv preprint arXiv:2608.20308}, 2026.

\bibitem[Liu et~al.(2022)]{hoi4d22}
Yunze Liu et~al.
\newblock {HOI4D}: A 4d egocentric dataset for category-level human-object interaction.
\newblock In \emph{IEEE Conf. Comput. Vis. Pattern Recog.}, 2022.

\bibitem[Mandi et~al.(2026)Mandi, Hou, Fox, Narang, Mandlekar, and Song]{dexmachina}
Zhao Mandi, Yifan Hou, Dieter Fox, Yashraj Narang, Ajay Mandlekar, and Shuran Song.
\newblock {DexMachina}: Functional retargeting for bimanual dexterous manipulation.
\newblock In \emph{Int. Conf. Mach. Learn.}, 2026.

\bibitem[Mazur et~al.(2026)Mazur, Karaev, Chang, et~al.]{agentstar}
Kirill Mazur, Nikita Karaev, Matthew Chang, et~al.
\newblock {AgentSTAR}: Agentic shape tracking and reconstruction from monocular videos.
\newblock \emph{arXiv preprint arXiv:2609.24487}, 2026.

\bibitem[Millerdurai et~al.(2026)Millerdurai, Wang, Xie, et~al.]{egoforce}
Christen Millerdurai, Shaoxiang Wang, Yaxu Xie, et~al.
\newblock {EgoForce}: Forearm-guided camera-space {3D} hand pose from a monocular egocentric camera.
\newblock In \emph{ACM SIGGRAPH Conference Papers}, 2026.

\bibitem[Nair et~al.(2022)Nair, Rajeswaran, Kumar, Finn, and Gupta]{r3m}
Suraj Nair, Aravind Rajeswaran, Vikash Kumar, Chelsea Finn, and Abhinav Gupta.
\newblock {R3M}: A universal visual representation for robot manipulation.
\newblock In \emph{Conf. Robot Learn.}, 2022.

\bibitem[On et~al.(2025)On, Gwak, Kang, Cha, Hwang, Hwang, and Baek]{bigs}
Jeongwan On, Kyeonghwan Gwak, Gunyoung Kang, Junuk Cha, Soohyun Hwang, Hyein Hwang, and Seungryul Baek.
\newblock {BIGS}: Bimanual category-agnostic interaction reconstruction from monocular videos via {3D} gaussian splatting.
\newblock In \emph{IEEE Conf. Comput. Vis. Pattern Recog.}, 2025.

\bibitem[{OpenRoboKit}(2026)]{roboskill}
{OpenRoboKit}.
\newblock {RoboSkills}: A minimal set of agent workflows and tools for robotics.
\newblock \url{https://github.com/openrobokit/roboskills}, 2026.
\newblock Open-source software.

\bibitem[Paliwal et~al.(2026)Paliwal, Etukuru, Liang, et~al.]{dai}
Bhawna Paliwal, Haritheja Etukuru, William Liang, et~al.
\newblock Do as {I} do: Dexterous manipulation data from everyday human videos.
\newblock In \emph{Conf. Robot Learn.}, 2026.

\bibitem[Pan et~al.(2025)Pan, Wang, Qi, et~al.]{spider}
Chaoyi Pan, Changhao Wang, Haozhi Qi, et~al.
\newblock {SPIDER}: Scalable physics-informed dexterous retargeting.
\newblock \emph{arXiv preprint arXiv:2511.09484}, 2025.

\bibitem[Pavlakos et~al.(2024)Pavlakos, Shan, Radosavovic, et~al.]{hamer}
Georgios Pavlakos, Dandan Shan, Ilija Radosavovic, et~al.
\newblock Reconstructing hands in {3D} with transformers.
\newblock In \emph{IEEE Conf. Comput. Vis. Pattern Recog.}, 2024.

\bibitem[Potamias et~al.(2025)Potamias, Zhang, Deng, et~al.]{wilor}
Rolandos~Alexandros Potamias, Jinglei Zhang, Jiankang Deng, et~al.
\newblock {WiLoR}: End-to-end {3D} hand localization and reconstruction in the wild.
\newblock In \emph{IEEE Conf. Comput. Vis. Pattern Recog.}, 2025.

\bibitem[Qureshi et~al.(2025)Qureshi, Garg, Yandun, Held, Kantor, and Silwal]{splatsim}
Mohammad~Nomaan Qureshi, Sparsh Garg, Francisco Yandun, David Held, George Kantor, and Abhisesh Silwal.
\newblock {SplatSim}: Zero-shot sim2real transfer of {RGB} manipulation policies using gaussian splatting.
\newblock In \emph{IEEE Int. Conf. Robot. Autom.}, 2025.

\bibitem[Shaw et~al.(2022)Shaw, Bahl, and Pathak]{videodex}
Kenneth Shaw, Shikhar Bahl, and Deepak Pathak.
\newblock {VideoDex}: Learning dexterity from internet videos.
\newblock In \emph{Conf. Robot Learn.}, 2022.

\bibitem[Shi et~al.(2026)Shi, Ye, Liu, et~al.]{agile}
Jin-Chuan Shi, Binhong Ye, Tao Liu, et~al.
\newblock {AGILE}: Hand-object interaction reconstruction from video via agentic generation.
\newblock In \emph{ACM SIGGRAPH Conference Papers}, 2026.

\bibitem[Wang et~al.(2024)Wang, Shi, Wang, Zhang, Fei-Fei, and Liu]{dexcap}
Chen Wang, Haochen Shi, Weizhuo Wang, Ruohan Zhang, Li Fei-Fei, and C.~Karen Liu.
\newblock {DexCap}: Scalable and portable mocap data collection system for dexterous manipulation.
\newblock In \emph{Robotics: Science and Systems}, 2024.

\bibitem[Wang et~al.(2025)Wang, He, Parelli, Gebhardt, Fan, and Song]{magichoi}
Shibo Wang, Haonan He, Maria Parelli, Christoph Gebhardt, Zicong Fan, and Jie Song.
\newblock {MagicHOI}: Leveraging {3D} priors for accurate hand-object reconstruction from short monocular video clips.
\newblock In \emph{Int. Conf. Comput. Vis.}, 2025.

\bibitem[Wang et~al.(2026)]{vidihand}
Yuxi Wang et~al.
\newblock The surprising effectiveness of video diffusion models for hand motion reconstruction.
\newblock \emph{arXiv preprint arXiv:2606.30308}, 2026.

\bibitem[Wen et~al.(2023)Wen, Tremblay, Blukis, et~al.]{bundlesdf}
Bowen Wen, Jonathan Tremblay, Valts Blukis, et~al.
\newblock {BundleSDF}: Neural {6-DoF} tracking and {3D} reconstruction of unknown objects.
\newblock In \emph{IEEE Conf. Comput. Vis. Pattern Recog.}, 2023.

\bibitem[Wu et~al.(2026)Wu, Yao, He, et~al.]{toporetarget}
Jielin Wu, Shenzhe Yao, Guanqi He, et~al.
\newblock {TopoRetarget}: Interaction-preserving retargeting for dexterous manipulation.
\newblock \emph{arXiv preprint arXiv:2606.16272}, 2026.

\bibitem[Xie et~al.(2026)Xie, Cao, Weng, et~al.]{human2robot}
Sicheng Xie, Haidong Cao, Zejia Weng, et~al.
\newblock {Human2Robot}: Learning robot actions from paired human-robot videos.
\newblock In \emph{AAAI Conf. Artif. Intell.}, 2026.

\bibitem[Yu et~al.(2025)Yu, Zafeiriou, and Birdal]{dynhamr}
Zhengdi Yu, Stefanos Zafeiriou, and Tolga Birdal.
\newblock {Dyn-HaMR}: Recovering {4D} interacting hand motion from a dynamic camera.
\newblock In \emph{IEEE Conf. Comput. Vis. Pattern Recog.}, 2025.

\bibitem[Zhan et~al.(2024)Zhan, Yang, Zhao, et~al.]{oakink2}
Xinyu Zhan, Lixin Yang, Yifei Zhao, et~al.
\newblock {OakInk2}: A dataset of bimanual hands-object manipulation in complex task completion.
\newblock In \emph{IEEE Conf. Comput. Vis. Pattern Recog.}, 2024.

\bibitem[Zhu et~al.(2026{\natexlab{a}})Zhu, Liu, Jain, et~al.]{v2d}
Xinghao Zhu, Zixi Liu, Shalin Jain, et~al.
\newblock Learning dexterous manipulation using contact wrench guidance from human demonstration.
\newblock In \emph{Conf. Robot Learn.}, 2026{\natexlab{a}}.
\newblock NVIDIA Isaac Video-to-Data (V2D) program; \url{https://nvidia-isaac.github.io/video_to_data/}.

\bibitem[Zhu et~al.(2026{\natexlab{b}})Zhu, Cai, Wang, et~al.]{mint}
Zijie Zhu, Weiren Cai, Yizhou Wang, et~al.
\newblock {MINT}: A unified model for world-space camera and hand motion estimation from scalable egocentric pipeline supervision.
\newblock \emph{arXiv preprint arXiv:2609.04958}, 2026{\natexlab{b}}.

\bibitem[{\noopsort{ZZZa}}Hoda{\v n} et~al.(2018)]{hodan2018bop}
Tom{'a}{\v s} {\noopsort{ZZZa}}Hoda{\v n} et~al.
\newblock {BOP}: Benchmark for 6{D} object pose estimation.
\newblock In \emph{Eur. Conf. Comput. Vis.}, 2018.

\bibitem[{\noopsort{ZZZb}}Hampali et~al.(2020)]{hampali2020honnotate}
Shreyas {\noopsort{ZZZb}}Hampali et~al.
\newblock {HOnnotate}: A method for 3{D} annotation of hand-object poses from videos.
\newblock In \emph{IEEE Conf. Comput. Vis. Pattern Recog.}, 2020.

\bibitem[{\noopsort{ZZZc}}{HANDS Workshop Organizers}(2025)]{handsworkshop}
{\noopsort{ZZZc}}{HANDS Workshop Organizers}.
\newblock {HANDS} workshop challenges ({ECCV} 2024 and {ICCV} 2025), 2025.
\newblock Challenge tracks: MegoTrack, ARCTIC Bi-CAIR, and others.

\bibitem[{\noopsort{ZZZd}}Zhang et~al.(2025){\noopsort{ZZZd}}Zhang, Deng, Ma, et~al.]{hawor}
Jinglei {\noopsort{ZZZd}}Zhang, Jiankang Deng, Chao Ma, et~al.
\newblock {HaWoR}: World-space hand motion reconstruction from egocentric videos.
\newblock In \emph{IEEE Conf. Comput. Vis. Pattern Recog.}, 2025.

\end{thebibliography}
}

\providecommand{\maketitlesupplementary}{\twocolumn[\centering{\LARGE\bfseries Supplementary Material for\\ EgoHOIR: A Benchmark for Hand--Object Interaction Recovery from Egocentric Video}\par\bigskip]}
\egohoirclassspacing

\clearpage
\setcounter{page}{1}
\maketitlesupplementary
\setcounter{section}{0}
\renewcommand{\thesection}{\Alph{section}}
\setcounter{table}{0}
\renewcommand{\thetable}{S\arabic{table}}
\setcounter{figure}{0}
\renewcommand{\thefigure}{S\arabic{figure}}
\setcounter{equation}{0}
\renewcommand{\theHsection}{S\arabic{section}}
\renewcommand{\theHsubsection}{S\arabic{section}.\arabic{subsection}}
\makeatletter
\@tempcnta=0
\loop\advance\@tempcnta\@ne
  \expandafter\edef\csname egohoir@page@page.\number\@tempcnta\endcsname{page.S\number\@tempcnta}%
\ifnum\@tempcnta<500\repeat
\renewcommand{\HyperDestNameFilter}[1]{\@ifundefined{egohoir@page@#1}{#1}{\csname egohoir@page@#1\endcsname}}
\makeatother

\section{Comparison with Existing Benchmarks}
\label{supp:compare}

Table~\ref{tab:supp_compare} compares representative hand, object, and hand--object benchmarks under their official evaluation protocols.

\begin{table*}[t]
\centering
\footnotesize
\setlength{\tabcolsep}{4.5pt}
\renewcommand{\arraystretch}{1.12}
\caption{\textbf{Comparison with existing evaluation protocols.} \bench{} evaluates complete hand--object recovery from egocentric RGB video and an object name, jointly assessing hand pose, object geometry and motion, and their spatial relationships while accounting for missing and failed outputs across multiple datasets.}
\label{tab:supp_compare}
\begin{tabular}{@{}p{3.8cm}c@{\hspace{3pt}}c@{\hspace{3pt}}c@{\hspace{3pt}}c@{\hspace{3pt}}c@{\hspace{3pt}}c@{\hspace{3pt}}c@{\hspace{3pt}}c@{}}
\toprule
& Input & \multicolumn{4}{c}{Recovery evaluation} & \multicolumn{3}{c}{System-level protocol} \\
\cmidrule(lr){2-2}\cmidrule(lr){3-6}\cmidrule(l){7-9}
Benchmark / task & No GT model & Hand & Obj.\ shape & Obj.\ motion & HOI & Obj.\ grounding & Recovery cov. & Multi-source \\
\midrule
EgoDex (traj.\ pred.)~\cite{egodex} & --- & \checkmark & $\times$ & $\times$ & $\times$ & $\times$ & $\times$ & $\times$ \\
HO-3D (hand track)~\cite{hampali2020honnotate} & --- & \checkmark & $\times$ & $\times$ & $\times$ & $\times$ & $\times$ & $\times$ \\
DexYCB~\cite{chao2021dexycb} & $\times$ & \checkmark & $\times$ & \checkmark & $\times$ & $\times$ & $\times$ & $\times$ \\
BOP (6D localization)~\cite{hodan2018bop} & $\times$ & $\times$ & $\times$ & \checkmark & $\times$ & $\times$ & \checkmark & \checkmark \\
MegoTrack~\cite{handsworkshop} & --- & \checkmark & $\times$ & $\times$ & $\times$ & $\times$ & $\times$ & \checkmark \\
HOT3D (hand track)~\cite{hot3d25} & --- & \checkmark & $\times$ & $\times$ & $\times$ & $\times$ & $\times$ & $\times$ \\
HOT3D (6D localization)~\cite{hot3d25,hodan2018bop} & $\times$ & $\times$ & $\times$ & \checkmark & $\times$ & $\times$ & \checkmark & $\times$ \\
HOI4D (cat.-level track.)~\cite{hoi4d22} & \checkmark & $\times$ & $\times$ & \checkmark & $\times$ & $\times$ & $\times$ & $\times$ \\
\midrule
ARCTIC (motion rec.)~\cite{fan2023arctic} & $\times$ & \checkmark & $\times$ & \checkmark & \checkmark & $\times$ & $\times$ & $\times$ \\
ARCTIC Bi-CAIR~\cite{fan2023arctic,handsworkshop} & \checkmark & \checkmark & \checkmark & $\times$ & \checkmark & $\times$ & $\times$ & $\times$ \\
\midrule
\textbf{\bench{} (ours)} & \textbf{\checkmark} & \textbf{\checkmark} & \textbf{\checkmark} & \textbf{\checkmark} & \textbf{\checkmark} & \textbf{\checkmark} & \textbf{\checkmark} & \textbf{\checkmark} \\
\bottomrule
\end{tabular}
\vspace{2pt}
\parbox[t]{0.96\textwidth}{\scriptsize
\textbf{Note.} $\checkmark$/$\times$ indicate whether the evaluated protocol does or does not satisfy a criterion; --- denotes a criterion not applicable to the task. \emph{No GT model}: methods receive no ground-truth reference object model at evaluation. \emph{HOI}: hand--object spatial relationships, not necessarily physical contact. \emph{Obj.\ grounding}: the task itself requires localizing the target object from raw video given only an object name, unlike CAD-based detection of known models. \emph{Recovery cov.}: availability-style accounting for missing or failed outputs; threshold-based accuracy is not equivalent to \bench{}'s clip-level availability. Comparisons refer to each benchmark's official task protocol. BOP and HOT3D use model-based 6D localization (HOT3D follows BOP~2024); MegoTrack and ARCTIC Bi-CAIR use HANDS 2024--2025 challenge protocols. BOP reports average recall of pose estimates~\cite{hodan2018bop}; HOT3D scores submitted frames only~\cite{hot3d25}; Bi-CAIR uses hand-relative Chamfer from per-frame vertices~\cite{handsworkshop}; ARCTIC baselines use pre-scanned geometry~\cite{fan2023arctic}.}
\end{table*}

\textbf{Comparison with existing evaluation protocols.}
Existing benchmarks evaluate complementary aspects of hand--object recovery.
DexYCB evaluates hand and object pose estimation as separate tasks~\cite{chao2021dexycb}.
ARCTIC measures hand--object motion and contact using predefined object geometry~\cite{fan2023arctic}, while HOT3D's object-pose evaluation similarly assumes access to object models~\cite{hot3d25}.
HANDS Bi-CAIR evaluates unknown-object surface reconstruction and hand-relative geometry from pre-cropped RGB videos~\cite{handsworkshop}.
These protocols leave different parts of complete recovery outside the evaluation.
\bench{} instead starts from egocentric RGB video and an object name, requiring systems to localize the target object, reconstruct its geometry, and recover hand--object motion.
The benchmark evaluates both component accuracy and hand--object spatial relationships, while accounting for missing and failed outputs across multiple datasets.

\textbf{Relevance to robot manipulation.}
Reconstructing interactive environments for robot learning requires object geometry as well as hand--object trajectories.
Object pose alone does not provide the surfaces needed to model grasping and contact.
Whereas HANDS Bi-CAIR evaluates reconstructed object geometry from submitted per-frame vertex positions~\cite{handsworkshop}, \bench{} requires an explicit object mesh and per-frame object poses alongside hand trajectories.
These representations are used by video-to-robot pipelines such as Do as I Do~\cite{dai} and AGILE~\cite{agile} for simulation-scene construction and motion retargeting.
\bench{} evaluates their recovery accuracy and availability, without directly assessing mesh topology, physical validity, or downstream robot-learning performance.

\section{Evaluation Protocol Details and Sensitivity Analyses}
\label{supp:thresholds}

\subsection{Registration and Surface Correspondence}
\label{supp:corr}
Predicted object meshes may differ from ground truth in vertex count, topology, local coordinate frame, and scale, making direct vertex-wise comparison unreliable. We therefore compare their surfaces without requiring shared vertices or mesh topology. Topology-dependent properties such as connectivity and watertightness are outside the evaluation.

For valid predictions, the predicted and ground-truth meshes are transformed into the camera coordinate system using their respective poses at the designated anchor frame. We estimate the registration transformation through principal-axis initialization, a bounded search over object-local anisotropic scales, and trimmed iterative closest point (ICP) registration, retaining the closest 85\% of correspondences. Separate deterministic surface samples are used for registration and geometric validation. A prediction passes the geometric gate only if its symmetric Chamfer distance is at most 5\,mm, bidirectional H95 is at most 10\,mm, and 10\,mm surface coverage reaches at least 95\% in both directions. Additional checks require residual-scale and RMS-radius ratios within $[0.90, 1.10]$, together with valid coordinates and positive depth. Predictions failing any criterion receive zero credit in the fixed-denominator hand--object score.

For accepted predictions, we select $K{=}50$ reference points from the ground-truth surface using farthest-point sampling with a fixed seed, yielding the same evaluation points across methods. The anchor-frame registration is used to establish one-to-one correspondences with the predicted surface through Hungarian matching, subject to geometric consistency checks. Corresponding points are represented on the original predicted mesh using barycentric coordinates and propagated through time using the method's own object poses and scale. The registration is used only for geometric validation and correspondence establishment; it is not applied to the predicted trajectory during accuracy evaluation. Object and hand--object errors are computed from the delivered predictions in the camera coordinate system.

\subsection{Normalization and Coverage-aware Scoring}
\label{supp:scoring}
The hand--object track uses the fixed-denominator scoring rule defined in the main text,
\[
S_{\mathrm{track}}=\frac{1}{|\mathcal{P}|}\sum_{i\in\mathcal{P}} A_i\, Q_i ,
\]
where $A_i$ denotes prediction availability and $Q_i$ denotes normalized recovery quality; in the hand-only track, each clip is weighted by its number of annotated hand-frame instances. Errors are converted to bounded accuracies using metric-specific caps. The hand-only track uses thresholds of 300 and 100\,mm for global and wrist-relative MPJPE, respectively. The hand--object track uses $T=(450, 200, 50, 400, 350)$\,mm for $D_N$, $D_V$, $D_L$, $D_{HO,V}$, and $D_{HO,L}$. These caps determine the relative contributions of the normalized metrics; their sensitivity is examined in Sec.~\ref{supp:capsens}.

For hand-only evaluation, $A_i$ is the fraction of required hand-frame instances with valid predictions, and $Q_i$ averages the two normalized hand accuracies. For hand--object evaluation, $A_i$ indicates a valid object prediction that passes the geometric gate, and $Q_i$ averages the five object and interaction accuracies. Missing or rejected object outputs receive zero score. If an object prediction passes the gate but lacks usable interaction outputs, its object accuracies are retained while the missing interaction terms contribute zero.

This distinction affects 13 CHORD outputs (five end-to-end and eight object-grounded). All 1063 gate-passing outputs contribute to object-error means and conditional quality $q$, whereas interaction-error means use only the 1050 outputs with valid interaction predictions (270/323/127/330 for CHORD e2e/CHORD og/DAI e2e/DAI og). The hand--object aggregate score $S$ retains the fixed 522-clip denominator for each evaluation condition.

\subsection{Normalization-cap Sensitivity}
\label{supp:capsens}
We assess the sensitivity of the scores to the normalization caps through individual and joint perturbations. Each cap is varied by factors of 0.50, 0.75, 1.25, and 1.50 while the remaining caps are held fixed (Table~\ref{tab:supp_capsens}). We also scale all five caps jointly by factors of 0.50, 0.75, 1.00, 1.25, and 1.50. Method outputs, geometric-gate decisions, and the 522-clip evaluation population remain unchanged.

\begin{table}[h]
\centering
\footnotesize
\setlength{\tabcolsep}{3.4pt}
\caption{\textbf{Sensitivity to normalization caps.} Each group varies one cap while keeping the other four at their official values. Each cell reports conditional quality $q$ and fixed-population score $S$ ($q/S$). Gate outcomes and the evaluation population are fixed; the official setting is highlighted. Joint scaling of all five caps is summarized in the text.}
\label{tab:supp_capsens}
\begin{tabular}{@{}lcccc@{}}
\toprule
Cap scale & CHORD e2e & DAI e2e & DAI og & CHORD og \\
\midrule
\multicolumn{5}{@{}l}{\emph{$D_N$ cap} ($0.45$\,m)} \\
0.50 & .471 / .248 & .594 / .144 & .597 / .378 & .457 / .290 \\
0.75 & .492 / .259 & .625 / .152 & .629 / .397 & .477 / .303 \\
\textbf{1.00 (official)} & \textbf{.512 / .270} & \textbf{.645 / .157} & \textbf{.649 / .410} & \textbf{.497 / .315} \\
1.25 & .528 / .278 & .660 / .161 & .663 / .419 & .514 / .326 \\
1.50 & .541 / .285 & .671 / .163 & .673 / .425 & .527 / .334 \\
\midrule
\multicolumn{5}{@{}l}{\emph{$D_V$ cap} ($0.2$\,m)} \\
0.50 & .457 / .241 & .590 / .144 & .592 / .374 & .442 / .280 \\
0.75 & .487 / .257 & .623 / .152 & .627 / .396 & .471 / .299 \\
\textbf{1.00 (official)} & \textbf{.512 / .270} & \textbf{.645 / .157} & \textbf{.649 / .410} & \textbf{.497 / .315} \\
1.25 & .529 / .279 & .661 / .161 & .665 / .420 & .516 / .327 \\
1.50 & .542 / .285 & .672 / .164 & .676 / .427 & .529 / .336 \\
\midrule
\multicolumn{5}{@{}l}{\emph{$D_L$ cap} ($0.05$\,m)} \\
0.50 & .477 / .251 & .599 / .146 & .602 / .380 & .461 / .292 \\
0.75 & .497 / .262 & .627 / .153 & .631 / .399 & .481 / .305 \\
\textbf{1.00 (official)} & \textbf{.512 / .270} & \textbf{.645 / .157} & \textbf{.649 / .410} & \textbf{.497 / .315} \\
1.25 & .525 / .276 & .656 / .160 & .661 / .418 & .509 / .323 \\
1.50 & .535 / .282 & .664 / .162 & .670 / .423 & .519 / .329 \\
\midrule
\multicolumn{5}{@{}l}{\emph{$D_{HO,V}$ cap} ($0.4$\,m)} \\
0.50 & .459 / .242 & .597 / .145 & .597 / .378 & .441 / .280 \\
0.75 & .490 / .258 & .625 / .152 & .629 / .398 & .473 / .300 \\
\textbf{1.00 (official)} & \textbf{.512 / .270} & \textbf{.645 / .157} & \textbf{.649 / .410} & \textbf{.497 / .315} \\
1.25 & .528 / .278 & .659 / .160 & .662 / .419 & .514 / .326 \\
1.50 & .540 / .285 & .669 / .163 & .671 / .424 & .527 / .334 \\
\midrule
\multicolumn{5}{@{}l}{\emph{$D_{HO,L}$ cap} ($0.35$\,m)} \\
0.50 & .468 / .247 & .610 / .148 & .613 / .387 & .451 / .286 \\
0.75 & .495 / .261 & .632 / .154 & .635 / .402 & .478 / .303 \\
\textbf{1.00 (official)} & \textbf{.512 / .270} & \textbf{.645 / .157} & \textbf{.649 / .410} & \textbf{.497 / .315} \\
1.25 & .524 / .276 & .654 / .159 & .658 / .416 & .509 / .323 \\
1.50 & .532 / .280 & .661 / .161 & .664 / .419 & .518 / .329 \\
\bottomrule
\end{tabular}
\end{table}

The official setting orders conditional quality as DAI og $>$ DAI e2e $>$ CHORD e2e $>$ CHORD og and the fixed-population score as DAI og $>$ CHORD og $>$ CHORD e2e $>$ DAI e2e. Across the 24 perturbed settings (20 single-cap, four joint), the $q$ ordering is preserved in 23; in one of them (the joint $\times$0.50 setting) DAI e2e narrowly exceeds DAI og, by at most 0.0030. The $S$ ordering is preserved in all 24 settings. The rankings are therefore stable under the tested perturbations; the only changes occur between the two DAI conditions, whose $q$ differ by 0.004 at the official setting.

\subsection{Surface-sampling Sensitivity}
We evaluate the sensitivity of the scores to the number of reference surface points $K$ selected from the ground-truth surface, using the official setting $K{=}50$ and alternatives $K\in\{20, 100, 200, 500\}$. Method outputs, registration transforms, geometric-gate decisions, and the 522-clip evaluation population are held fixed; only the number of reference points and the resulting surface correspondences change (Table~\ref{tab:supp_kresample}).

Both the fixed-population score and conditional quality keep their rankings at every tested $K$ and seed. Relative to $K{=}50$, the maximum absolute differences are 0.012 for $q$ and 0.006 for $S$, decreasing to 0.006 and 0.003 for $K \geq 100$. Re-sampling the reference points at $K{=}50$ with five other seeds changes $q$ by at most 0.0006 and $S$ by at most 0.0002 and preserves both rankings.

\subsection{Gate-threshold Sensitivity}
We assess the sensitivity of the geometric gate by varying one threshold at a time: Chamfer distance (3, 4, or 7\,mm), H95 (7 or 14\,mm), and bidirectional surface coverage (90\% or 98\%), while keeping the remaining criteria and validity checks fixed.

Relaxing any single criterion admits no additional outputs, as most rejected predictions fail multiple geometric conditions simultaneously. Jointly relaxing all three thresholds to 7\,mm, 14\,mm, and 90\% admits 171 additional outputs; the aggregate-score ordering remains unchanged, and DAI retains higher conditional quality under both conditions. This setting probes a more permissive geometric admission regime than the single-threshold perturbations.

Tightening the thresholds changes the aggregate scores without altering the ranking of the four system--condition pairs. The conditional-quality ordering of the two DAI conditions changes when Chamfer distance is reduced to 3\,mm or under the joint relaxation (0.636 versus 0.646 and 0.641 versus 0.653, respectively). Fig.~\ref{fig:supp_borderline} illustrates the geometric differences around the adopted coverage boundary: reconstructions below 95\% minimum bidirectional coverage exhibit substantial surface discrepancies, whereas accepted reconstructions generally conform more closely to the reference geometry. Together with the absence of new admissions under any single-threshold relaxation, these results support the threshold setting adopted in the main text: the official values lie at a visually grounded quality boundary, and the aggregate-score ranking remains stable under the tested perturbations.

\begin{figure*}[t]
\centering
\includegraphics[width=0.70\textwidth]{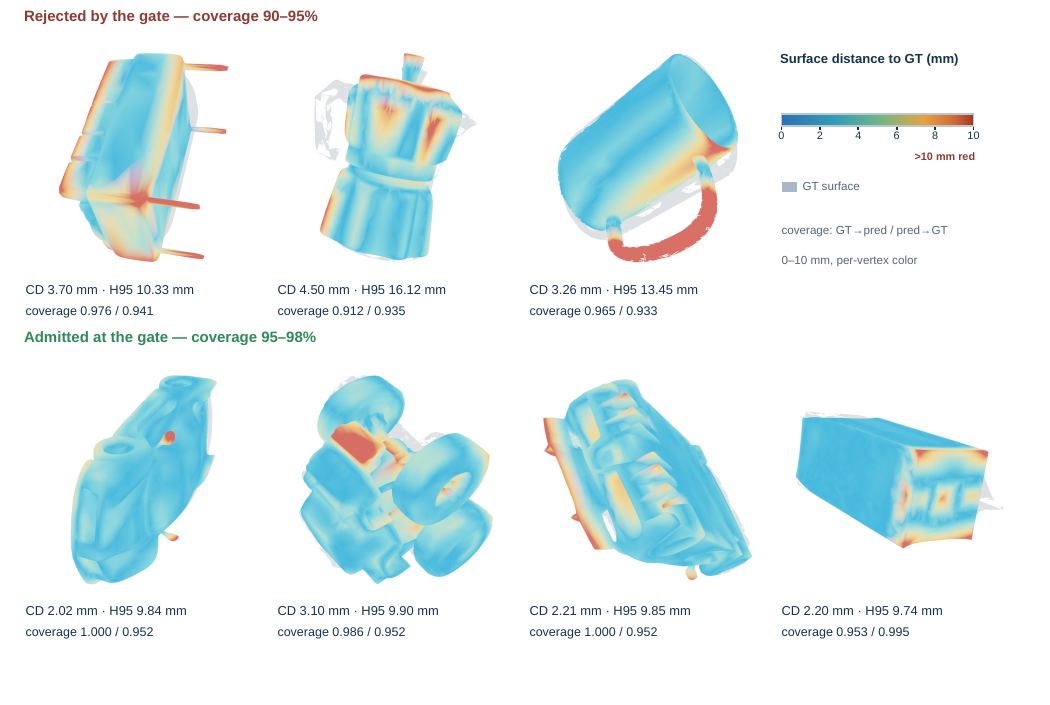}
\caption{\textbf{Borderline cases around the geometric-consistency gate.} Top row: three rejected reconstructions whose minimum bidirectional coverage lies in 90--95\%, exhibiting substantial surface discrepancies. Bottom row: four accepted reconstructions with minimum bidirectional coverage of 95--98\%, conforming closely to the reference geometry. Grey denotes the ground-truth surface; colors indicate the per-vertex distance from the registered prediction (0--10\,mm, saturated above). Each panel reports Chamfer distance, bidirectional H95, and directional coverage. These examples illustrate the geometric discrepancies associated with lower surface coverage and support the adopted geometric-consistency criteria.}\label{fig:supp_borderline}
\end{figure*}

\begin{table*}[t]
\centering
\footnotesize
\setlength{\tabcolsep}{7pt}
\caption{\textbf{Sensitivity to surface-sampling size.} Each cell reports conditional quality $q$ and the fixed-population score $S$ ($q/S$). The official setting is $K{=}50$, which yields the official scores of the main tables. Method outputs, geometric-gate decisions, registration transforms, and the evaluation population are held fixed.}
\label{tab:supp_kresample}
\begin{tabular}{@{}lccccc@{}}
\toprule
Condition & $K{=}20$ & $K{=}50$ (official) & $K{=}100$ & $K{=}200$ & $K{=}500$ \\
\midrule
CHORD e2e & .503 / .265 & \textbf{.512 / .270} & .515 / .271 & .516 / .272 & .517 / .272 \\
DAI e2e & .634 / .154 & \textbf{.645 / .157} & .648 / .158 & .650 / .158 & .651 / .158 \\
DAI og & .640 / .404 & \textbf{.649 / .410} & .652 / .412 & .654 / .413 & .654 / .414 \\
CHORD og & .488 / .310 & \textbf{.497 / .315} & .500 / .317 & .501 / .318 & .502 / .318 \\
\bottomrule
\end{tabular}
\end{table*}

\section{Corpus Admission and Quality Control}
\label{supp:admission}
Table~\ref{tab:supp_funnel} summarizes the screening of 25 candidate datasets for egocentric RGB video, interactions involving a single rigid target object, per-frame object poses, and synchronized hand annotations. Four sources provide eligible clips: HOT3D, HOI4D, H2O, and FPHA, with HOI4D restricted to rigid-object categories. Sources without accessible releases were assessed using their published documentation.

Final admission is determined at the clip level. Each retained clip must identify one manipulated target object with a consistent pose track, valid reference geometry, synchronized hand annotations, and verified anchor-frame visibility. Other objects may appear in the scene, and one or two hands may manipulate the same target. Clips involving multiple independently manipulated objects or articulated targets are excluded. Missing evidence for an admission criterion is not treated as a pass.

\begin{table*}[t]
\centering
\footnotesize
\setlength{\tabcolsep}{2pt}
\caption{\textbf{Screening of 25 candidate datasets.} Ego: native egocentric viewpoint; RGB: color video; Rigid: single manipulated rigid target; Pose: per-frame object poses; Hand: synchronized hand annotations. $\checkmark$ indicates that a criterion is satisfied, $\times$ that it is not, and $\sim$ conditional availability. Final clip admission additionally requires verified object identity, non-articulation, and exact temporal alignment. Sources without an accessible release were assessed from their publications. The four admitted datasets satisfy these requirements for the selected evaluation clips, with HOI4D restricted to rigid-object categories.}
\label{tab:supp_funnel}
\begin{tabular}{@{}l ccccc l@{}}
\toprule
& \multicolumn{5}{c}{Admission criterion} & \\
\cmidrule(lr){2-6}
Source & Ego & RGB & Rigid & Pose & Hand & Disposition \\
\midrule
\multicolumn{7}{@{}l}{\emph{Admitted into the corpus} (4 sources; 522 clips)} \\
HOT3D & $\checkmark$ & $\checkmark$ & $\checkmark$ & $\checkmark$ & $\checkmark$ & 281 clips \\
HOI4D & $\checkmark$ & $\checkmark$ & $\checkmark$ & $\checkmark$ & $\checkmark$ & 133 clips (rigid categories) \\
H2O & $\checkmark$ & $\checkmark$ & $\checkmark$ & $\checkmark$ & $\checkmark$ & 60 clips \\
FPHA & $\checkmark$ & $\checkmark$ & $\checkmark$ & $\checkmark$ & $\checkmark$ & 48 clips \\
\midrule
\multicolumn{7}{@{}l}{\emph{Excluded} (21 sources)} \\
DexYCB & $\times$ & $\checkmark$ & $\sim$ & $\checkmark$ & $\checkmark$ & Exocentric view \\
HO--3D & $\times$ & $\times$ & $\checkmark$ & $\times$ & $\checkmark$ & Exocentric view; no continuous video \\
OakInk--v1 & $\times$ & $\checkmark$ & $\checkmark$ & $\checkmark$ & $\checkmark$ & Exocentric view \\
ARCTIC & $\checkmark$ & $\checkmark$ & $\times$ & $\checkmark$ & $\checkmark$ & Articulated objects \\
GigaHands & $\times$ & $\checkmark$ & $\sim$ & $\times$ & $\sim$ & Exocentric view; pseudo-GT \\
OakInk2 & $\times$ & $\checkmark$ & $\times$ & $\checkmark$ & $\sim$ & Exocentric view; articulated objects \\
ContactPose & $\times$ & $\checkmark$ & $\checkmark$ & $\checkmark$ & $\checkmark$ & Exocentric view \\
EPIC--Contact & $\checkmark$ & $\times$ & $\checkmark$ & $\times$ & $\sim$ & Central-frame GT only \\
TACO & $\checkmark$ & $\checkmark$ & $\times$ & $\checkmark$ & $\checkmark$ & Audited interactions involve simultaneous manipulation of distinct objects \\
EgoPressure & $\checkmark$ & $\checkmark$ & $\times$ & $\times$ & $\sim$ & No object GT \\
EgoDex & $\checkmark$ & $\checkmark$ & $\times$ & $\times$ & $\sim$ & No object GT \\
Open--AoE & $\checkmark$ & $\checkmark$ & $\times$ & $\times$ & $\sim$ & No object GT \\
VITRA & $\checkmark$ & $\checkmark$ & $\times$ & $\times$ & $\sim$ & No object GT \\
AssemblyHands & $\checkmark$ & $\times$ & $\times$ & $\times$ & $\checkmark$ & Grayscale ego video; no object GT \\
Ego--Exo4D & $\checkmark$ & $\checkmark$ & $\times$ & $\times$ & $\sim$ & No object GT \\
H2O--3D & $\times$ & $\times$ & $\checkmark$ & $\checkmark$ & $\checkmark$ & Exocentric view; no continuous video \\
InterCap & $\times$ & $\checkmark$ & $\checkmark$ & $\sim$ & $\sim$ & Exocentric view \\
HOGraspNet & $\times$ & $\checkmark$ & $\sim$ & $\checkmark$ & $\checkmark$ & Exocentric view \\
AnyHand & $\times$ & $\times$ & $\times$ & $\times$ & $\checkmark$ & Synthetic images; no object GT \\
Ego2HandsPose & $\checkmark$ & $\checkmark$ & $\times$ & $\times$ & $\checkmark$ & No object GT \\
EgoVerse & $\checkmark$ & $\checkmark$ & $\times$ & $\times$ & $\sim$ & No object GT \\
\bottomrule
\end{tabular}
\end{table*}
Quality control verifies target-object identity, ground-truth validity, and exact temporal correspondence between video frames and annotations. Frame mappings are preserved without nearest-frame substitution or interpolation. Evaluation inputs are restricted to those permitted by each condition, and object-name prompts follow the official dataset annotations. Screening and mapping exceptions are documented for reproducibility.

\subsection{Corpus and Category Composition}
\label{supp:corpus}
EgoHOIR-v1 contains 522 evaluation clips totaling 75{,}391 frames: 281 from HOT3D, 133 from HOI4D, 60 from H2O, and 48 from FPHA (Table~\ref{tab:supp_corpus_comp}). Each clip contains at most 150 frames. Based on the annotated hands, the corpus includes 181 clips with one annotated hand and 341 with two annotated hands. These clips cover 50 dataset-specific object categories, counted separately across sources.

\begin{table}[h]
\centering
\footnotesize
\setlength{\tabcolsep}{4pt}
\caption{\textbf{Corpus composition by source.} We report clip and frame counts, frames per clip, unimanual/bimanual clip counts, and source-specific object categories. Uni/Bi denote clips requiring one/two annotated hands per frame, rather than independently verified one-/two-handed manipulation. HOT3D, HOI4D, and H2O clips contain 150 frames; FPHA clips contain up to 150 frames.}
\label{tab:supp_corpus_comp}
\begin{tabular}{@{}lcccccc@{}}
\toprule
Source & Clips & Frames & Frames/clip & Uni & Bi & Cats \\
\midrule
HOT3D & 281 & 42,150 & 150 & 0 & 281 & 33 \\
HOI4D & 133 & 19,950 & 150 & 133 & 0 & 5 \\
H2O & 60 & 9,000 & 150 & 0 & 60 & 8 \\
FPHA & 48 & 4,291 & Up to 150 & 48 & 0 & 4 \\
\midrule
\textbf{Total} & \textbf{522} & \textbf{75,391} & --- & \textbf{181} & \textbf{341} & \textbf{50} \\
\bottomrule
\end{tabular}
\end{table}

\begin{table*}[t]
\centering
\footnotesize
\setlength{\tabcolsep}{6pt}
\renewcommand{\arraystretch}{1.05}
\caption{\textbf{Object-category distribution.} HOT3D lists its five largest categories and aggregates the remaining 28; the other datasets list all categories. Categories are counted separately across datasets, and identical object names are not merged (e.g., \emph{bowl} appears in both HOT3D and HOI4D as distinct objects).}
\label{tab:supp_corpus_cat}
\begin{tabular}{@{}lr@{\hspace{10pt}}lr@{\hspace{10pt}}lr@{\hspace{10pt}}lr@{}}
\toprule
\multicolumn{2}{c}{\emph{HOT3D} (281)} & \multicolumn{2}{c}{\emph{HOI4D} (133)} & \multicolumn{2}{c}{\emph{H2O} (60)} & \multicolumn{2}{c}{\emph{FPHA} (48)} \\
Category & Clips & Category & Clips & Category & Clips & Category & Clips \\
\midrule
potato\_masher & 20 & bowl & 51 & book & 12 & juice-bottle & 16 \\
aria\_small & 18 & mug & 43 & cappuccino & 9 & salt & 13 \\
coffee\_pot & 16 & toycar & 20 & chips & 9 & liquid-soap & 12 \\
carton\_milk & 16 & bottle & 17 & spray & 8 & milk & 7 \\
can\_tomato\_sauce & 14 & kettle & 2 & espresso & 7 &  &  \\
other 28 categories & 197 &  &  & lotion & 7 &  &  \\
 &  &  &  & cocoa & 5 &  &  \\
 &  &  &  & milk & 3 &  &  \\\bottomrule
\end{tabular}
\end{table*}

The category distributions differ substantially across datasets (Table~\ref{tab:supp_corpus_cat}). HOT3D spans 33 categories, with no individual category contributing more than 20 clips. In contrast, HOI4D is concentrated on bowls and mugs, which together account for 94 of its 133 clips. H2O and FPHA cover eight and four categories, respectively. These differences highlight the uneven category composition of the benchmark and provide context for interpreting source-level evaluation results.

\section{Diagnostic Baseline: HaWoR}
\label{supp:hawor}
We additionally evaluate HaWoR~\cite{hawor} as a diagnostic hand-recovery baseline. Unlike the methods in the official comparison, its evaluated configuration receives privileged camera information: ground-truth camera intrinsics are supplied to its SLAM stage where the source provides them, while camera trajectories are estimated by the method itself (configuration in Sec.~\ref{supp:configs}). These inputs lie outside the official input protocol, so HaWoR is reported separately and excluded from the official hand-only ranking.
On the full 522-clip corpus, HaWoR achieves the highest raw-camera diagnostic score among the estimators listed in Table~\ref{tab:rawscore} (0.644, compared with 0.487 for Dyn-HaMR, 0.389 for MINT, 0.368 for ACE-Ego-Hand, and 0.307 for EgoForce). WiLoR is omitted only from this raw-camera diagnostic because its predicted depth is corrected using a focal length estimated from the input video rather than delivered in the capturing camera (Table~\ref{tab:supp_frames}); it remains included in the official hand-only evaluation under the protocol reported in the main text. On HOT3D, HaWoR achieves hand-instance coverage of 0.962, conditional quality of 0.646, and a hand-track score of 0.621 across 281 clips. On HOI4D, it produces predictions on 126 of 133 clips, with global and wrist-relative MPJPE of 59 and 34\,mm, respectively. These results suggest that HaWoR may be a useful option when accurate camera information is available.

\begin{table}[h]
\centering
\footnotesize
\caption{\textbf{Raw-camera diagnostic scores.} Scores are computed with the same formula as Table~1 of the main paper and are listed separately only because HaWoR uses dataset camera intrinsics, which are supplied where available; HaWoR is therefore excluded from the official hand-only ranking.}
\label{tab:rawscore}
\begin{tabular}{@{}lc@{}}
\toprule
Method & Raw-camera diagnostic score \\
\midrule
HaWoR (diagnostic) & 0.644 \\
Dyn-HaMR & 0.487 \\
MINT & 0.389 \\
ACE-Ego-Hand & 0.368 \\
EgoForce & 0.307 \\
\bottomrule
\end{tabular}
\end{table}

\section{Human-Verified Object-Grounded Masks}
\label{supp:ogmask}
The object-grounded (og) condition provides CHORD and DAI with identical, human-verified target-object masks to isolate downstream recovery from each pipeline's own object-grounding stage. Initial masks are generated using SAM3 video segmentation, prompted with the official object name and a ground-truth-derived positive point at the anchor frame. This additional supervision is used only to construct the diagnostic og inputs and is not available in the official end-to-end setting.
All retained clips undergo manual inspection, and incorrect masks are corrected before evaluation, either by adjusting the generation prompt or by editing the mask directly. Mask validation additionally checks target-object consistency using the angular deviation between the mask-centroid and ground-truth object rays (15$^\circ$ threshold) and, where sustained contact is annotated, the distance between the mask centroid and hand evidence (0.20 image-width threshold). These checks complement manual verification and help prevent incorrect object assignments.
The finalized masks preserve exact correspondence with the original video frames, without temporal interpolation or resampling. Both pipelines receive the same corrected masks. Manual corrections are applied only to the shared diagnostic masks; the end-to-end predictions remain unchanged. This setting enables a more controlled comparison of downstream recovery with externally supplied object grounding, rather than an evaluation of the pipelines' own grounding capabilities.

\section{Hand-Only Execution Accounting}
\label{supp:handfail}
The hand-recovery evaluation covers 522 clips across seven evaluated systems: five standalone hand estimators and the hand components of CHORD and DAI. HaWoR is additionally evaluated as a diagnostic baseline (Sec.~\ref{supp:hawor}). Method-side failures remain in the evaluation population and receive no credit for missing predictions. Importantly, completing a clip does not imply valid hand predictions for every annotated frame.

Table~\ref{tab:handfail-clips} summarizes execution outcomes for the five standalone estimators and diagnostic HaWoR. MINT and WiLoR complete all 522 clips, whereas Dyn-HaMR has the most failures among the standalone estimators (28). Across the six methods listed, 50 failures arise from handedness mismatches (21), minimum track-length constraints (18), camera-motion estimation failures (9), and undetected hands (2). These failures are distinct from incomplete hand trajectories within successfully processed clips.

\begin{table}[h]
\centering
\footnotesize
\caption{\textbf{Hand-recovery execution outcomes.} The 50 method-side failures comprise 36 from the standalone estimators and 14 from HaWoR. Completed clips contain at least one valid hand-frame prediction but do not necessarily have full hand-frame coverage. CHORD and DAI are not included.}
\label{tab:handfail-clips}
\begin{tabular}{@{}lcc@{}}
\toprule
Method & Completed clips & Method-side failures \\
\midrule
ACE-Ego-Hand & 520 / 522 & 2 \\
Dyn-HaMR & 494 / 522 & 28 \\
EgoForce & 516 / 522 & 6 \\
HaWoR & 508 / 522 & 14 \\
MINT & 522 / 522 & 0 \\
WiLoR & 522 / 522 & 0 \\
\bottomrule
\end{tabular}
\end{table}

\section{Method Configurations}
\label{supp:configs}
Benchmark clips preserve their native frame indices and frame rates without evaluator-side temporal resampling; orientation, cropping, and resizing follow each method's documented input handling. The official end-to-end condition provides RGB video and the target-object name, whereas the diagnostic object-grounded condition additionally supplies the shared masks of Sec.~\ref{supp:ogmask}. Methods may apply their own frame selection---for example, AGILE's generation stage samples at most 16 frames (Sec.~\ref{supp:agentic}); agentic probe configurations are described separately in the same section.

\paragraph{Native output conventions of evaluated systems.}
Hand predictions are evaluated in the per-frame camera coordinate system. Because methods differ in their native output conventions, method-specific adapters map their predictions into the evaluation frame using quantities provided by the methods themselves or derived from the input video (Table~\ref{tab:supp_frames}); no ground-truth-derived alignment is applied to the official hand predictions.

\begin{table*}[t]
\centering
\footnotesize
\setlength{\tabcolsep}{4pt}
\renewcommand{\arraystretch}{1.0}
\caption{\textbf{Native output conventions and adapter mappings.} Native conventions follow the systems' papers and official repositories; the mapping column follows the benchmark's adapter implementation. No ground-truth-derived transform is applied to the official hand predictions (main-text Sec.~3); the diagnostic HaWoR configuration, which receives ground-truth camera intrinsics, is described in Sec.~\ref{supp:hawor}. No public document names CHORD's output frame explicitly; its description follows the technical report and documentation. Dyn-HaMR's paper uses DPVO for camera motion while its released code recommends VIPE (both supported); DAI inherits camera motion from its hand tracker.}
\label{tab:supp_frames}
\begin{tabular}{@{}>{\raggedright\arraybackslash}p{2.5cm}>{\raggedright\arraybackslash}p{2.6cm}>{\raggedright\arraybackslash}p{2.3cm}>{\raggedright\arraybackslash}p{2.0cm}>{\raggedright\arraybackslash}p{5.7cm}@{}}
\toprule
System & Native output frame & Camera motion & Metric scale & Mapping into the evaluation camera frame \\
\midrule
WiLoR~\cite{wilor} & Per-frame camera space (fixed-focal convention) & Not used & Local hand geometry metric; depth not & Lateral translation used as delivered, with native \texttt{cam\_t} following a fixed focal convention (5000/256 $\times$ the image long side) rather than an estimate of the capturing camera; depth scaled by the ratio of a focal length estimated from the input video (monocular MoGe, median over five frames per clip) to the fixed focal length, leaving hand size, pose, and wrist-relative geometry unchanged \\
Dyn-HaMR~\cite{dynhamr} & World frame & Estimated (SLAM), jointly refined & Up to scale (learned factor) & Method-exported per-frame \texttt{camera\_T\_world} inverted and applied exactly once; no ground-truth camera alignment \\
MINT~\cite{mint} & World space, composed from camera-frame states & Jointly predicted with hands & Claimed (after scale-correction stage) & Decoded from the per-frame camera-frame hand state (\texttt{transl\_cam}); the world-space composition is not consumed \\
EgoForce~\cite{egoforce} & Camera space (root-relative, lifted by a ray-space solver) & Not used & Claimed & No transform; native OpenCV-axis camera output is used directly \\
ACE-Ego-Hand~\cite{acehand} & Per-frame camera space & Not estimated; intrinsics-free mode & Claimed & No transform; native camera-space joints consumed as the per-frame camera joints \\
CHORD~\cite{v2d} & Shared, gravity-aligned, roughly-metric scene frame & Estimated (SLAM initialization), jointly refined & Roughly metric (depth-anchored) & Native per-frame wrist pose in camera and hand scale, propagated through the method's fixed chain (local MANO $\to$ left-hand mirror $\to$ uniform scale about the vertex centroid $\to$ add \texttt{cam\_t}) \\
DAI~\cite{dai} & Camera coordinates after gravity alignment & Delegated to the hand tracker (SLAM-based) & Near metric (hand-scale-anchored) & The tracker's per-frame camera-space hand joints consumed directly; \texttt{camera\_T\_world} not exported; hand-anchored translation/scale optimization without a ground-truth fit \\
\bottomrule
\end{tabular}
\end{table*}

\paragraph{Registration and scoring.}
Registration follows the anchor-frame alignment and geometric consistency criteria described in Sec.~\ref{supp:corr}. It is used only for geometric validation and surface correspondence, without modifying the predicted trajectories used for accuracy evaluation. Scoring follows the fixed-population protocol defined in the main text.
\paragraph{Runtime measurement protocol.}
We report throughput in clips per hour, derived from per-clip wall-clock execution times on an NVIDIA RTX 5090 GPU, following the measurement protocol of Fig.~6 in the main text. The reported measurements reflect the recorded execution durations of the evaluated methods and are intended to characterize the computational cost of practical recovery workflows.
\paragraph{Scope and limitations.}
The evaluated systems represent a selection of current hand estimators and recovery pipelines rather than an exhaustive survey; recent joint hand--object reconstruction methods~\cite{hold,bigs,magichoi,easyhoi,hort,ghost} are not included. Potential overlap between model pretraining data and evaluation sources cannot be fully excluded because some training datasets are not publicly documented.

\section{Failure Analysis and Qualitative Examples}
\label{supp:gallery}
Table~\ref{tab:grounding_quality_e2e} breaks down end-to-end recovery outcomes by data source. CHORD passes the geometric gate on 275 of 522 clips, with most unsuccessful outputs attributed to registration or geometric gating (137 clips). In contrast, DAI passes 127 clips and fails at object grounding on 290, including 197 of the 281 HOT3D clips.

\textbf{Geometric reconstruction remains a major source of failure.} Even when the target object is identified, CHORD has 15 end-to-end outputs rejected by the scale-boundary check, while other rejected cases exhibit incomplete object surfaces that cannot be corrected through pose alignment alone.

\begin{figure*}[t]
\centering
\includegraphics[width=0.78\textwidth]{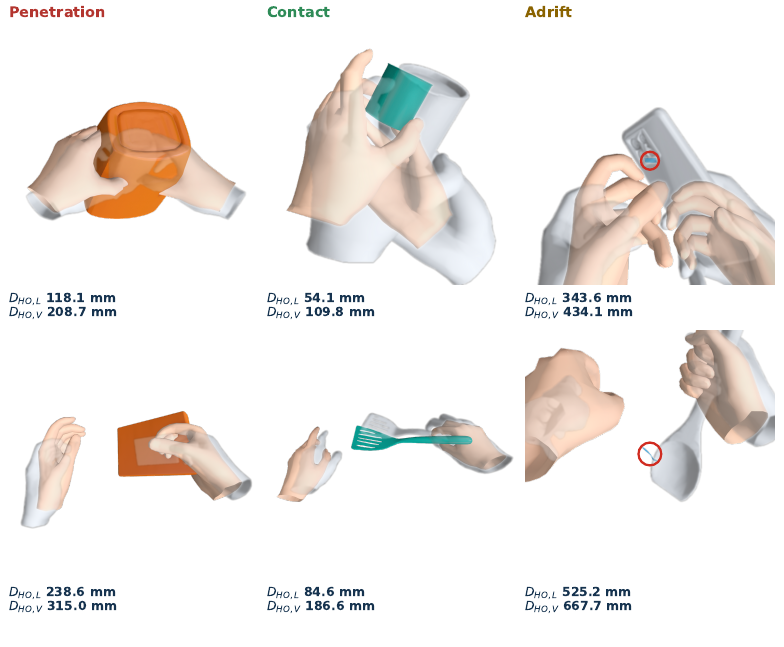}
\caption{\textbf{Hand--object interaction quality among geometrically valid reconstructions.} Six examples that pass the object geometric gate are grouped into three qualitative configurations: penetration, correct contact, and spatial drift. Each panel overlays the predicted and ground-truth hand--object configurations in a common camera view and reports the corresponding interaction errors, $D_{HO,L}$ and $D_{HO,V}$. The correct-contact examples exhibit substantially lower errors than the penetration and drift cases, despite all six satisfying the same object geometric gate. These examples illustrate how the interaction metrics capture spatial inconsistencies that object geometry validation alone cannot reveal.}\label{fig:supp_interaction}
\end{figure*}

\textbf{Geometric validity does not guarantee interaction quality.} Figure~\ref{fig:supp_interaction} further examines six geometrically accepted reconstructions exhibiting different hand--object configurations. The penetration cases produce substantial errors in both relative distance ($D_{HO,L}=118.1$--$238.6$\,mm) and relative displacement ($D_{HO,V}=208.7$--$315.0$\,mm). In contrast, the two correct-contact cases yield low errors of $54.1$--$84.6$\,mm and $109.8$--$186.6$\,mm, respectively; we regard these as correct hand--object contact, as the residual error is small and partly attributable to the object reconstruction itself rather than to incorrect contact. The object-pose drift cases exhibit the largest errors, reaching $525.2$\,mm in relative distance and $667.7$\,mm in relative displacement, despite largely preserved object shape and scale. Although all six predictions pass the object geometric gate, their interaction errors differ substantially and align with the qualitative differences in the recovered hand--object configurations. Both metrics measure errors in relative hand--object distance and displacement rather than penetration depth or contact forces, and these six examples are representative cases rather than a systematic validation. They illustrate the complementary role of interaction metrics in evaluating recovery quality beyond object geometry alone.

\begin{table}[h]
\centering
\footnotesize
\setlength{\tabcolsep}{2pt}
\caption{\textbf{Per-source recovery outcomes.} Failure categories follow Table~3 of the main paper, with Pass reported as the number of gate-passing clips.}
\label{tab:grounding_quality_e2e}
\begin{tabular}{@{}l cccc cccc@{}}
\toprule
& \multicolumn{4}{c}{\emph{CHORD e2e}} & \multicolumn{4}{c}{\emph{DAI e2e}} \\
\cmidrule(lr){2-5}\cmidrule(l){6-9}
Source & Ground. & Reg./gate & Exec. & Pass & Ground. & Reg./gate & Exec. & Pass \\
\midrule
HOT3D & 85 & 70 & 0 & 126 & 197 & 10 & 23 & 51 \\
HOI4D & 0 & 49 & 0 & 84 & 4 & 52 & 14 & 63 \\
H2O & 7 & 9 & 0 & 44 & 45 & 0 & 2 & 13 \\
FPHA & 0 & 9 & 18 & 21 & 44 & 0 & 4 & 0 \\
Total & 92 & 137 & 18 & 275 & 290 & 62 & 43 & 127 \\
\bottomrule
\end{tabular}
\end{table}

\section{Agentic Recovery Protocols}
\label{supp:agentic}
\label{supp:prompts}
AGILE and RoboSkills are evaluated on a fixed 80-clip subset, with 20 clips sampled from each of the four data sources using a fixed random seed; the clips are drawn from existing benchmark slices without new extraction. The agentic outputs and the CHORD and DAI reference rows are evaluated with the same ground truth, registration gate, and scoring as the full-corpus evaluation, on this fixed 80-clip subset; the results are not pooled with the full-corpus evaluation.

AGILE follows its generation, preprocessing, and optimization stages. The generation stage uses the official object name and up to 16 uniformly sampled video frames, without ground-truth-based frame selection, under a fixed generation configuration. Native object masks are predicted by the method from the text prompt---the condition reported in the main-text agentic comparison---whereas ground-truth-seeded masks, where evaluated, constitute a separate diagnostic condition outside the official end-to-end input. Object-pose errors are evaluated on the frames for which AGILE provides pose predictions.

RoboSkills is evaluated through a remote executor using the official object-name prompts. Its delivered reconstructions and iterative refinement records are retained, although complete per-clip prompt transcripts are unavailable, which limits the reproducibility of its internal agentic decisions.

Output availability is distinguished from geometric validity. RoboSkills produces available reconstructions for 46 of the 80 clips, of which 25 pass the geometric gate; the remaining 34 clips fail at the object-mask generation stage and remain in the fixed scoring population as zeros. AGILE passes the geometric gate on 57 of 80 clips. These counts illustrate the distinction between obtaining a reconstruction and producing an output that satisfies the benchmark's geometric consistency requirements.

\section{AgentSTAR Object-Only Diagnostic}
\label{supp:agentstar}
Unlike complete hand--object recovery pipelines, AgentSTAR reconstructs object geometry and sparse keyframe poses without producing full-sequence object trajectories or hand estimates. We therefore conduct a separate exploratory object-only evaluation on 20 clips with available reconstruction products, comprising 10 from HOT3D and 10 from HOI4D. This diagnostic focuses on the quality of available object reconstructions rather than complete recovery or end-to-end coverage.

AgentSTAR iteratively reconstructs the object from primitives and estimates keyframe poses using rendered feedback. Its evaluated configuration receives benchmark-provided object masks and per-frame camera information---inputs beyond the official end-to-end protocol---and builds a procedural mesh representation through render-based refinement. We apply anchor-frame registration and assess the reconstructions with a 15-frame temporal diagnostic; of the 20 selected clips, 19 yield evaluable results.

\begin{table}[h]
\centering
\footnotesize
\setlength{\tabcolsep}{2pt}
\caption{\textbf{Object-only diagnostic on 20 clips (median, mm).} AgentSTAR is evaluated on 19 evaluable outputs under a 15-frame keyframe protocol, whereas CHORD and DAI use their gate-passing full-sequence outputs on the same subset. For this diagnostic, errors are computed after applying the anchor-frame registration transform to the reconstructions. The evaluable subsets and temporal protocols differ; the results are descriptive and do not constitute a direct ranking.}
\label{tab:supp_agentstar}
\begin{tabular}{@{}lcccc@{}}
\toprule
Method & $N$ & $D_N$ & $D_V$ & $D_L$ \\
\midrule
CHORD e2e & 10 & 100.9 & 74.8 & 3.3 \\
DAI e2e & 9 & 122.9 & 58.8 & 3.4 \\
AgentSTAR & 19 & 118.0 & 25.4 & 3.7 \\
\bottomrule
\end{tabular}
\end{table}
Table~\ref{tab:supp_agentstar} reports the object reconstruction errors of AgentSTAR and the two complete pipelines on this subset. AgentSTAR achieves a median displacement-vector error of 25.4\,mm on its evaluable keyframes, compared with 74.8\,mm for CHORD and 58.8\,mm for DAI on their respective gate-passing outputs. However, the methods differ in both evaluable subsets and temporal protocols---AgentSTAR is scored on sparse keyframes, whereas CHORD and DAI are evaluated over complete sequences---so these results serve as exploratory diagnostics rather than a direct performance ranking.

\section{Additional Quantitative Analyses}
\label{supp:persource}
This section provides complementary analyses of source-level performance, statistical uncertainty, matched-clip comparisons, source weighting, and the relationship between object and interaction errors. All official results follow the evaluation protocol and fixed-population scoring conventions of the main text.

\begin{table}[h]
\centering
\footnotesize
\setlength{\tabcolsep}{2pt}
\caption{\textbf{Per-source hand recovery.} Coverage and MPJPE follow Table~1 of the main paper, computed separately for each source. MPJPE values are in mm. Best values within each source are bolded.}
\label{tab:supp_hand_source}
\begin{tabular}{@{}lcccc@{}}
\toprule
Method & Cov.\ (\%) $\uparrow$ & MPJPE$_{\mathrm{glob}}$ $\downarrow$ & MPJPE$_{\mathrm{rr}}$ $\downarrow$ & Score $\uparrow$ \\
\midrule
\multicolumn{5}{@{}l}{\emph{HOT3D (281 clips)}} \\
DAI e2e & \textbf{96.0} & \textbf{186.0} & \textbf{30.5} & \textbf{0.52} \\
CHORD e2e & 85.3 & 497.2 & 98.6 & 0.08 \\
Dyn-HaMR & 87.4 & 520.8 & 30.8 & 0.38 \\
WiLoR & 87.5 & 192.1 & 46.7 & 0.39 \\
MINT & 95.7 & 242.7 & 72.9 & 0.26 \\
ACE-Ego-Hand & 39.6 & 223.4 & 70.6 & 0.12 \\
EgoForce & 84.3 & 245.7 & 91.8 & 0.15 \\
\midrule
\multicolumn{5}{@{}l}{\emph{HOI4D (133 clips)}} \\
DAI e2e & 96.6 & 78.5 & 25.3 & 0.72 \\
CHORD e2e & 98.1 & 675.6 & 26.7 & 0.63 \\
Dyn-HaMR & 98.1 & 138.1 & 24.9 & 0.66 \\
WiLoR & 98.3 & 165.2 & 29.1 & 0.57 \\
MINT & \textbf{100.0} & 148.2 & 24.8 & 0.66 \\
ACE-Ego-Hand & \textbf{100.0} & \textbf{47.8} & \textbf{23.5} & \textbf{0.80} \\
EgoForce & 94.5 & 232.6 & 43.4 & 0.54 \\
\midrule
\multicolumn{5}{@{}l}{\emph{H2O (60 clips)}} \\
DAI e2e & \textbf{100.0} & 85.8 & 16.4 & 0.78 \\
CHORD e2e & 91.7 & 125.6 & 24.0 & 0.61 \\
Dyn-HaMR & 99.7 & 59.1 & 12.3 & 0.85 \\
WiLoR & \textbf{100.0} & 87.5 & 20.2 & 0.75 \\
MINT & \textbf{100.0} & 185.6 & 15.9 & 0.65 \\
ACE-Ego-Hand & \textbf{100.0} & \textbf{8.5} & \textbf{6.2} & \textbf{0.95} \\
EgoForce & 99.9 & 68.0 & 16.8 & 0.81 \\
\midrule
\multicolumn{5}{@{}l}{\emph{FPHA (48 clips)}} \\
DAI e2e & 90.8 & 96.3 & 45.2 & 0.58 \\
CHORD e2e & 48.1 & 133.7 & 41.7 & 0.27 \\
Dyn-HaMR & 45.3 & 246.3 & \textbf{25.6} & 0.30 \\
WiLoR & 57.5 & \textbf{55.9} & 26.0 & 0.45 \\
MINT & 97.3 & 126.0 & 45.8 & 0.55 \\
ACE-Ego-Hand & \textbf{100.0} & 64.2 & 30.6 & \textbf{0.74} \\
EgoForce & 25.3 & 295.9 & 66.4 & 0.11 \\
\bottomrule
\end{tabular}
\end{table}

\begin{table*}[t]
\centering
\footnotesize
\setlength{\tabcolsep}{4pt}
\renewcommand{\arraystretch}{1.08}
\caption{\textbf{Per-source hand--object recovery.} All metrics follow Table~2 of the main paper, computed separately for each source. $N$ denotes the number of clips; Pass reports gate-passing count and percentage. Object errors (mm) and conditional quality $q$ average over gate-passing clips, while $S$ accounts for all clips within each source. Interaction errors (mm) average over the $N_{\mathrm{int}}$ clips with usable interaction outputs; the 13 null-interaction clips (five CHORD e2e, eight CHORD og) score zero for both interaction accuracies.}
\label{tab:supp_hoi_source}
\begin{tabular}{@{}lc c ccc cc c cc@{}}
\toprule
& & & \multicolumn{3}{c}{Object (mm) $\downarrow$} & \multicolumn{2}{c}{Hand--Object (mm) $\downarrow$} & & & \\
\cmidrule(lr){4-6}\cmidrule(lr){7-8}
Source & $N$ & Pass & $D_N$ & $D_V$ & $D_L$ & $D_{\mathrm{HO},V}$ & $D_{\mathrm{HO},L}$ & $N_{\mathrm{int}}$ & $q$ $\uparrow$ & $S$ $\uparrow$ \\
\midrule
\multicolumn{11}{@{}l}{\emph{CHORD e2e (official)}} \\
HOT3D & 281 & 126 (44.8) & 395.4 & 136.0 & 54.0 & 350.4 & 232.7 & 126 & 0.32 & 0.15 \\
HOI4D & 133 & 84 (63.2) & 148.1 & 56.2 & 11.1 & 170.6 & 102.7 & 83 & 0.70 & 0.44 \\
H2O & 60 & 44 (73.3) & 128.5 & 108.0 & 13.4 & 152.9 & 74.3 & 44 & 0.67 & 0.49 \\
FPHA & 48 & 21 (43.8) & 125.8 & 102.7 & 38.8 & 142.9 & 71.6 & 17 & 0.54 & 0.24 \\
\midrule
\multicolumn{11}{@{}l}{\emph{DAI e2e (official)}} \\
HOT3D & 281 & 51 (18.1) & 197.3 & 94.1 & 15.7 & 167.4 & 92.8 & 51 & 0.63 & 0.11 \\
HOI4D & 133 & 63 (47.4) & 175.2 & 67.3 & 13.5 & 151.3 & 104.5 & 63 & 0.68 & 0.32 \\
H2O & 60 & 13 (21.7) & 169.5 & 198.5 & 19.0 & 158.4 & 77.4 & 13 & 0.54 & 0.12 \\
FPHA & 48 & 0 (0.0) & --- & --- & --- & --- & --- & 0 & --- & 0.00 \\
\midrule
\multicolumn{11}{@{}l}{\emph{DAI og (diagnostic)}} \\
HOT3D & 281 & 171 (60.9) & 258.5 & 83.2 & 17.5 & 204.2 & 126.4 & 171 & 0.59 & 0.36 \\
HOI4D & 133 & 72 (54.1) & 87.6 & 58.3 & 14.5 & 79.7 & 43.5 & 72 & 0.78 & 0.42 \\
H2O & 60 & 55 (91.7) & 130.4 & 134.0 & 17.2 & 111.2 & 50.2 & 55 & 0.66 & 0.60 \\
FPHA & 48 & 32 (66.7) & 154.9 & 87.5 & 22.2 & 138.9 & 85.7 & 32 & 0.65 & 0.43 \\
\midrule
\multicolumn{11}{@{}l}{\emph{CHORD og (diagnostic)}} \\
HOT3D & 281 & 186 (66.2) & 396.9 & 129.8 & 47.8 & 337.1 & 220.7 & 186 & 0.35 & 0.23 \\
HOI4D & 133 & 64 (48.1) & 95.5 & 63.8 & 9.2 & 151.0 & 81.8 & 63 & 0.75 & 0.36 \\
H2O & 60 & 54 (90.0) & 106.4 & 115.0 & 10.4 & 139.1 & 57.9 & 54 & 0.70 & 0.63 \\
FPHA & 48 & 27 (56.3) & 131.6 & 109.8 & 34.8 & 153.4 & 79.3 & 20 & 0.54 & 0.31 \\
\bottomrule
\end{tabular}
\renewcommand{\arraystretch}{1.0}
\end{table*}
\subsection{Per-Source Performance}
\textbf{Hand recovery varies across data sources.} Tables~\ref{tab:supp_hand_source} and~\ref{tab:supp_hoi_source} report hand recovery and complete hand--object recovery separately for HOT3D, HOI4D, H2O, and FPHA; all metrics follow the main-text aggregation and fixed-population scoring conventions, applied within each source. For hand estimation, ACE-Ego-Hand achieves full or near-full coverage on three sources but only 39.6\% on HOT3D, while H2O yields the lowest wrist-relative MPJPE for every evaluated hand-recovery method.

\textbf{Object grounding raises DAI's pass rate on every data source.} DAI's end-to-end geometric pass rate is 18.1\% on HOT3D, 47.4\% on HOI4D, 21.7\% on H2O, and 0\% on FPHA. Providing target-object masks raises it to 60.9\%, 54.1\%, 91.7\%, and 66.7\%, respectively. Thus, externally supplied object grounding improves DAI's geometric pass rate on all four data sources, while the end-to-end pass rate itself remains strongly source-dependent.

\begin{table}[t]
\centering
\footnotesize
\setlength{\tabcolsep}{4pt}
\caption{\textbf{Bootstrap confidence intervals for $S$ and $q$.} Marginal 95\% percentile intervals from 1{,}000 whole-clip resamples (fixed seed); point estimates equal the main-text values and are omitted. The intervals characterize clip-level resampling variation and are not a paired significance test.}
\label{tab:supp_boot}
\begin{tabular}{@{}lcc@{}}
\toprule
Condition & $S$ 95\% CI & $q$ 95\% CI \\
\midrule
CHORD e2e & [0.241, 0.297] & [0.481, 0.541] \\
DAI e2e & [0.134, 0.184] & [0.614, 0.678] \\
DAI og & [0.383, 0.441] & [0.631, 0.667] \\
CHORD og & [0.289, 0.341] & [0.472, 0.522] \\
\bottomrule
\end{tabular}
\end{table}

\begin{table}[h]
\centering
\footnotesize
\setlength{\tabcolsep}{2.4pt}
\renewcommand{\arraystretch}{0.90}
\caption{\textbf{Matched accepted-clip comparison.} Matched gate-passed subsets: 104 clips (end-to-end) and 272 (object-grounded); interaction metrics additionally require usable interaction outputs on both sides (103 and 268 clips, respectively). Means over the matched clips (errors in mm, lower is better; $q$ higher is better); $\Delta$=DAI$-$CHORD for the interaction metrics and $q$, with 95\% percentile CIs from 10{,}000 paired bootstrap resamples.}
\label{tab:supp_matched}
\begin{tabular}{@{}lrrr@{}}
\toprule
Quantity & CHORD & DAI & $\Delta$ [95\% CI] \\
\midrule
\multicolumn{4}{@{}l}{\emph{End-to-end} ($n{=}104$)} \\
$D_N$ & 241 & 182 & --- \\
$D_V$ & 98 & 88 & --- \\
$D_L$ & 28.7 & 15.2 & --- \\
$D_{HO,V}$ & 244 & 158 & $-$86 [$-$131, $-$48] \\
$D_{HO,L}$ & 158 & 97 & $-$62 [$-$102, $-$27] \\
$q$ & .541 & .650 & +.109 [+.062, +.156] \\
\midrule
\multicolumn{4}{@{}l}{\emph{Object-grounded} ($n{=}272$)} \\
$D_N$ & 272 & 195 & --- \\
$D_V$ & 114 & 87 & --- \\
$D_L$ & 32.9 & 17.5 & --- \\
$D_{HO,V}$ & 256 & 157 & $-$100 [$-$128, $-$73] \\
$D_{HO,L}$ & 160 & 93 & $-$67 [$-$93, $-$43] \\
$q$ & .496 & .645 & +.149 [+.120, +.180] \\
\bottomrule
\end{tabular}
\end{table}

\begin{table}[t]
\centering
\footnotesize
\setlength{\tabcolsep}{4pt}
\caption{\textbf{Sensitivity to source weighting.} $S_d$: fixed-population score within each source; $S_{\mathrm{macro}}$: unweighted mean of $S_d$; $S$: official clip-weighted score.}
\label{tab:supp_macro}
\begin{tabular}{@{}lcccccc@{}}
\toprule
& \multicolumn{4}{c}{Per-source $S_d$} & & \\
\cmidrule(lr){2-5}
Condition & HOT3D & HOI4D & H2O & FPHA & $S_{\mathrm{macro}}$ & $S$ (official) \\
\midrule
CHORD e2e & .145 & .445 & .491 & .237 & .330 & .270 \\
DAI e2e & .114 & .323 & .116 & .000 & .138 & .157 \\
DAI og & .359 & .422 & .605 & .434 & \textbf{.455} & .410 \\
CHORD og & .229 & .360 & .626 & .305 & .380 & .315 \\
\bottomrule
\end{tabular}
\end{table}

\subsection{Uncertainty and Matched Comparison}
Table~\ref{tab:supp_boot} reports 95\% confidence intervals for the overall score $S$ and conditional quality $q$, estimated from 1{,}000 whole-clip bootstrap resamples of each condition's fixed 522-clip population; within each resample, $S$ averages $A_iQ_i$ over all drawn clips and $q$ over the gate passes drawn. Under both the end-to-end and the object-grounded condition, the marginal intervals of CHORD and DAI are disjoint for both quantities. These intervals characterize variation under clip-level resampling and should not be interpreted as a formal paired test of method differences.

\label{supp:matched}
Because CHORD and DAI pass the geometric gate on different subsets, we additionally compare their results on clips accepted by both systems (Table~\ref{tab:supp_matched}); interaction metrics additionally require usable interaction outputs, following the null-interaction convention of Sec.~\ref{supp:thresholds}. The matched sets contain 104 clips under the end-to-end condition and 272 in the object-grounded condition. We report differences as DAI minus CHORD, with 95\% percentile confidence intervals from 10{,}000 paired bootstrap resamples.

\textbf{DAI retains its interaction-quality advantage on matched clips.} The paired confidence intervals for interaction-error and conditional-quality differences exclude zero under both conditions, and DAI's means are also lower for the three object errors. DAI's quality advantage therefore cannot be explained solely by differences in the systems' accepted-clip populations.

\subsection{Source-Weighting Sensitivity}
\label{supp:macro}
\textbf{Source weighting does not change the aggregate ranking.} The official score weights clips equally, giving larger data sources greater influence on the aggregate; HOT3D contributes 281 of the 522 clips and therefore receives the largest weight. Table~\ref{tab:supp_macro} additionally reports $S_{\mathrm{macro}}$, the unweighted mean of the four source-level fixed-population scores, as a diagnostic. Both aggregations order the conditions alike: DAI og ($S_{\mathrm{macro}}$ 0.455, official $S$ 0.410), CHORD og (0.380, 0.315), CHORD e2e (0.330, 0.270) and DAI e2e (0.138, 0.157). The source-level scores still spread widely: DAI e2e reaches 0.323 on HOI4D and 0.000 on FPHA, where no clip passes the gate, and CHORD og ranges from 0.626 on H2O to 0.229 on HOT3D. The clip-weighted score remains the official benchmark metric.

\subsection{Object--Interaction Error Dependence}
\label{supp:objcorr}
\textbf{Object accuracy does not guarantee interaction accuracy.} We examine whether accurate object recovery can serve as a reliable proxy for hand--object interaction quality, using Spearman rank correlation over gate-passing clips with usable interaction outputs (270/323/127/330 condition-level outputs for CHORD e2e, CHORD og, DAI e2e, and DAI og; 1050 in total, not distinct clips). The correlation between object-position error $D_N$ and interaction-vector error $D_{HO,V}$ is strong in all four conditions: $\rho=0.81$ for CHORD e2e, $0.77$ for CHORD og, $0.85$ for DAI e2e and $0.86$ for DAI og. These metrics share an object-point error term, which may partly account for their correlation.

Only 9 of the 1050 outputs combine a below-median object-position error with an interaction-vector error of at least 0.5\,m (three for CHORD e2e, six for CHORD og, none for DAI). Among clips with a below-median object-position error, the median $D_{HO,V}$ is 77--134\,mm, against 173--284\,mm for the remaining clips. Correlations between object-shape error $D_L$ and interaction-distance error $D_{HO,L}$ are weak for DAI ($\rho=0.27$ and $0.12$) and moderate to strong for CHORD ($0.48$ and $0.65$). Interaction errors remain substantial even on clips with lower object-position errors, so hand--object spatial relationships still need to be evaluated separately from object reconstruction quality. The observed associations do not, however, identify whether a particular interaction error originates from the hand estimate, the object estimate, or both.

\end{document}